\documentclass[11pt,letterpaper]{article}
\usepackage[T1]{fontenc}
\usepackage[margin=0.90in,top=0.84in,bottom=0.95in,footskip=29pt]{geometry}
\usepackage{amsmath,amsthm}
\usepackage{newtxtext,newtxmath}
\usepackage{microtype}
\usepackage{graphicx,xcolor,booktabs,multirow,tabularx,placeins}
\usepackage[font=small,labelfont=bf,labelsep=period]{caption}
\usepackage[numbers,sort&compress]{natbib}
\usepackage{xurl}
\usepackage[colorlinks=true]{hyperref}
\definecolor{linkblue}{rgb}{0.08,0.25,0.48}
\hypersetup{allcolors=linkblue,pdfauthor={Zhenkun Zhou, Zhanhong Wu, Baiying Li, Jun Zhang},pdftitle={From Calendar Dates to Holiday Phases: A Transformer With Hierarchical Event Memory for Multi-Store Sales Forecasting}}
\newtheorem{proposition}{Proposition}
\newenvironment{tablenotes}{\par\smallskip\begin{minipage}{\linewidth}\footnotesize}{\end{minipage}\par}

\title{From Calendar Dates to Holiday Phases:\\[3pt]
A Transformer With Hierarchical Event Memory\\[3pt]
for Multi-Store Sales Forecasting}
\author{Zhenkun Zhou\textsuperscript{1,2}\quad
Zhanhong Wu\textsuperscript{3,*}\quad
Baiying Li\textsuperscript{3}\quad
Jun Zhang\textsuperscript{1}}
\date{}
\makeatletter
\renewcommand{\maketitle}{%
\begin{center}
{\LARGE\bfseries \@title\par}
\vspace{13pt}
{\large \@author\par}
\vspace{7pt}
{\small
\textsuperscript{1}School of Artificial Intelligence\\
\textsuperscript{2}China Consumption Big Data Academy\\
\textsuperscript{3}School of Management and Engineering\\[2pt]
Capital University of Economics and Business, Beijing 100070, China\\[4pt]
\textsuperscript{*}Corresponding author: Zhanhong Wu
(\href{mailto:wzh001@cueb.edu.cn}{wzh001@cueb.edu.cn})\par}
\end{center}}
\makeatother

\begin{document}
\maketitle

\begin{abstract}
Multi-store retail demand forecasting degrades sharply during moving lunar holidays and statutory adjusted workdays, when demand surges shift across the solar calendar from year to year and vary widely in amplitude across stores. Global deep forecasting models typically rely on fixed lookback windows and contemporaneous calendar indicators, leaving them unable to align cross-year event phases or selectively combine historical trajectories across store hierarchies. We propose the Transformer With Hierarchical Event Memory (THEM), an interpretable probabilistic multi-horizon forecasting architecture that embeds a causal four-level event-phase memory directly into temporal self-attention. THEM uses multi-scale depthwise convolutions to absorb small calendar-shift offsets, coverage-masked cross-attention to weight retrieved store and peer trajectories, and decomposed residual calibration to generate non-crossing predictive quantiles. Evaluated on a multi-year panel of 3,971 Chinese retail stores against statistical regressions, gradient-boosted trees, and modern deep forecasting architectures, THEM substantially improves point, probabilistic, and inventory-aligned accuracy during moving holidays while maintaining equivalent accuracy on ordinary days.

Retrieval-augmented transformers; Hierarchical cross-learning
\end{abstract}

%% ============================================================
\section{Introduction}
\label{sec:intro}

Retail chains depend on accurate daily store-level sales forecasts to coordinate replenishment across hundreds or thousands of outlets \citep{garg2022optimization,liu2022rough}. Network-level aggregates hide local imbalances: forecast errors that cancel across a chain can still leave one store stocked out and another holding excess inventory. When planning replenishment several weeks ahead, an intelligent forecasting system must anticipate both when a demand surge will occur and how strongly each individual store will respond.

Deep learning architectures trained across multiple related series have made strong progress in multi-horizon forecasting by sharing temporal representations across entities \citep{ma2024metalearning,wang2023spatiotemporal}. Cross-series learning is especially helpful for annual holidays, because even a retailer with millions of daily records observes each festival only once per year at any single store. The challenge is to borrow statistical strength from peer stores without washing out the distinct demand amplitude of the target store.

Pooling holiday histories across years first requires matching comparable days. When a holiday moves on the solar calendar---such as the Chinese Spring Festival, which shifted by 19 calendar days between 2025 and 2026---the same Gregorian date can fall before the peak in one year and after it in the next. We define a target day's \emph{event phase} as its signed offset in days relative to the holiday date, negative before the holiday and positive afterward. Calendar features help neural models recognize special days \citep{huber2020daily}, and architectures such as the Temporal Fusion Transformer (TFT) \citep{lim2021temporal} and multiscale Transformers \citep{xu2025multiscale} can condition future steps on known calendar covariates. Yet with a 56-day lookback window, the encoder never sees the previous year's holiday observations.

Two strategies have been explored to bridge long temporal gaps. Rule-based methods match special days across years directly from the calendar \citep{arora2018rule}, whereas similarity-based retrieval methods such as RAFT \citep{han2025retrieval} fetch historical segments that resemble recent observations and extrapolate from what followed. For a 28-day retail forecast, however, recent sales often look completely ordinary even when the fourth forecast week lands on a holiday peak. Indexing historical memory by known holiday phase allows the model to retrieve prior-year trajectories before any surge enters the observed series.

Deciding whose history to retrieve is equally important. Across our pre-test retail panel, stores share a highly coherent Spring Festival temporal profile (mean cross-store correlation $0.74$), while each store's relative peak amplitude persists strongly across years (mean Spearman rank correlation $0.69$; Figure~\ref{fig:motiv}). Peer groups therefore provide a stable estimate of the holiday shape, whereas a store's own past curves anchor its response magnitude. How much weight to place on each source depends on store history length, store attributes, and surrounding weekends or statutory adjusted workdays.

To capture both timing alignment and store-level heterogeneity, we propose the Transformer With Hierarchical Event Memory (THEM) for 28-day probabilistic forecasting of daily store revenue. For each forecast day near a major holiday, THEM retrieves four strictly causal historical profiles---from the target store, its enterprise peers, its provincial peers, and the full panel---normalized relative to each historical year's pre-holiday baseline. Multi-scale depthwise convolutions capture $\pm 1$--$2$ day peak shifts caused by weekday and adjusted-workday rearrangements, and coverage-masked cross-attention weights the available sources dynamically. The decoder receives both the raw profiles and their learned retrieval summaries prior to temporal self-attention, followed by a residual calibration head that adjusts the median and non-crossing quantile intervals on event days.

The main contributions of this study are summarized as follows:
\begin{enumerate}
    \item \textbf{Hierarchical event-phase memory:} We formulate a causal four-level historical memory indexed by holiday phase rather than Gregorian date, enabling multi-horizon neural models to retrieve prior-year event trajectories without extending lookback windows.
    \item \textbf{Phase-aware retrieval and quantile calibration:} We design an end-to-end retrieval block combining multi-scale depthwise phase convolutions, coverage-masked cross-attention, uncompressed decoder fusion, and residual quantile calibration, supported by a bias--variance analysis of phase alignment and cross-store pooling.
    \item \textbf{Industrial-scale empirical validation:} Evaluated on 3,971 Chinese retail stores (104,638 out-of-sample forecast windows across five holiday occurrences), THEM reduces overall WAPE from $21.22\%$ (standard TFT) to $17.79\%$ with direct prior concatenation and further to $17.51\%$ with the full retrieval architecture, cutting Spring Festival WAPE from $32.70\%$ (TFT) and $21.63\%$ (direct concatenation) to $20.91\%$ (Tables~\ref{tab:main} and~\ref{tab:horizon_holiday}).
\end{enumerate}

%% ============================================================
\section{Literature Review}
\label{sec:lit}

\subsection{Learning Across Stores in Retail Forecasting}
Modern forecasting systems leverage cross-series data both during model training and at inference time. During training, global deep networks share parameters across many related series to overcome limited per-series history. In trade and commodity forecasting, \citet{ma2024metalearning} combine multicommodity STL decomposition with meta-learning to share temporal knowledge across series with sparse observations. Spatiotemporal attention architectures similarly capture shared dynamics alongside cross-entity correlations, as demonstrated by dual-stage attention Conv-LSTM networks \citep{xiao2021dualstage} and spatiotemporal self-attention extensions of LSTNet \citep{wang2023spatiotemporal}. Other cross-learning paradigms cluster similar series \citep{bandara2020forecasting} or pair global deep factors with series-specific stochastic processes \citep{wang2019deepfactors}. In retail demand planning, large benchmarks such as the M5 competition \citep{makridakis2022m5,spiliotis2022product} and promotional inventory studies \citep{liu2022rough,garg2022optimization} emphasize that store-level replenishment requires calibrated predictive intervals rather than point forecasts alone.

At inference time, a forecaster can also aggregate signals explicitly from peer entities. Adaptive weighted aggregation has proved effective for combining multiple predictive signals in complex non-stationary series \citep{hussain2022predictive}. For annual retail holidays, sharing each store's normalized response relative to its pre-holiday baseline balances two opposing effects: peer pooling dampens idiosyncratic noise from an unusual prior season at one outlet, whereas retaining the store's own history avoids under-predicting locations whose sales consistently surge above the group mean.

In multi-chain retail networks, enterprise affiliation and geographic province form overlapping hierarchies---a single chain operates across multiple provinces, and each province hosts multiple chains. Classical grouped forecasting reconciles predictions so that disaggregated forecasts sum coherently to group totals \citep{hyndman2011optimal,wickramasuriya2019optimal}. Here, we use enterprise and provincial memberships to construct structured cross-store memory banks for store-level prediction without imposing aggregation constraints on chain or regional totals.

\subsection{Holiday Timing in Multi-Horizon Forecasts}
Classical calendar adjustment models separate recurring holiday shifts from trading-day variation through linear regression \citep{bell1983modeling,findley1998new}. In daily retail forecasting, \citet{huber2020daily} expand special-day indicators to include pre- and post-holiday windows, while \citet{arora2018rule} apply calendar rules to select comparable past days in electricity load forecasting. Even after matching holiday phases across years, weekday and adjusted-workday rearrangements can shift demand peaks by one or two days, motivating local temporal filtering over neighboring phases.

Deep multi-horizon forecasters incorporate future calendar indicators directly into the decoding pathway. Recurrent quantile architectures and TFT condition multi-step predictions on known future covariates \citep{wen2017multi,lim2021temporal}, while N-BEATSx and TiDE integrate exogenous variables through basis expansions and dense encoder--decoder projections \citep{olivares2023neural,das2023long}. Recent intelligent systems studies further combine multiscale decomposition, frequency analysis, and attention for complex non-stationary series: \citet{xu2025multiscale} introduce a multiscale fusion Transformer integrating frequency-domain decomposition with adaptive graph convolution, \citet{vivas2025lstm} pair LSTM networks with wavelet decomposition for multi-scale uncertainty modeling, and \citet{meng2023probabilistic} develop deep probabilistic systems for interval forecasting under extreme events. TimeXer couples endogenous patch attention with exogenous cross-attention \citep{wang2024timexer}, and MQTransformer aligns future decoder steps with past encoder states \citep{chen2022mqtransformer}. Because prior-year holidays fall well outside a 56-day lookback window and moving lunar holidays break fixed frequency harmonics, explicit cross-year phase retrieval supplies structural context that local lookback encoders and frequency transforms cannot directly observe.

\begin{table}[!htbp]
\centering\footnotesize
\caption{Holiday information used by the seven core benchmarks, the direct concatenation baseline, and THEM.}
\label{tab:capabilities}
\fontsize{9}{11}\selectfont
\setlength{\tabcolsep}{4pt}
\renewcommand{\arraystretch}{1.1}
\begin{tabularx}{\textwidth}{@{}l>{\raggedright\arraybackslash}p{0.30\textwidth}>{\raggedright\arraybackslash}X@{}}
\toprule
Model & Forecasting method & Inputs and use of holiday information \\
\midrule
Seasonal Naive (DOW) & Same-weekday median & Sales on the same weekday in the preceding four weeks. \\
\midrule
DeepAR \citep{salinas2020deepar} & Recurrent network & \multirow{5}{=}{All five models use recent sales, store attributes, and known calendar features. In these configurations, their inputs exclude explicit holiday profiles from earlier years.} \\
N-BEATSx \citep{olivares2023neural} & Basis expansion with covariates & \\
TiDE \citep{das2023long} & Dense encoder--decoder & \\
TimeXer \citep{wang2024timexer} & Patch and variate attention & \\
TFT \citep{lim2021temporal} & Variable selection and attention & \\
\midrule
LightGBM + Priors \citep{ke2017lightgbm} & Gradient-boosted trees & Four historical profiles as predictors for each quantile. \\
TFT + ConcatPrior & Direct concatenation & Profiles, availability, dispersion, and an event indicator. \\
THEM & Event-phase retrieval & Same inputs as TFT + ConcatPrior, with learned weights. \\
\bottomrule
\end{tabularx}
\par\smallskip
\parbox{\textwidth}{\fontsize{9}{11}\selectfont \textit{Note.} Profiles summarize the store, its enterprise peers, its provincial peers, and the full panel. Section~\ref{sec:exp} details the experimental configurations.}
\end{table}

\subsection{Retrieval Across Time and Across Series}
Retrieval-augmented time series models differ primarily in how they query historical memory. RAFT searches past training sequences for segments resembling the current lookback window and incorporates the subsequent historical trajectories \citep{han2025retrieval}. TS-RAG retrieves semantically similar segments via a pretrained encoder and fuses them with foundation model representations \citep{ning2025tsrag}. In retail demand forecasting, MQ-ReTCNN retrieves cross-product representations and aggregates them with cross-entity attention \citep{yang2022mqretcnn}. Together, these studies highlight two design questions for retail chains: which historical periods are relevant, and which peer stores should contribute within those periods.

THEM addresses both questions simultaneously. Rather than querying by recent input similarity---which fails when pre-holiday sales still appear normal---it indexes historical trajectories by the known holiday identity and future event phase. It then constructs four hierarchical source profiles (own store, enterprise peers, provincial peers, and full panel) and learns context-dependent attention weights across those sources for every forecast day.

Table~\ref{tab:capabilities} separates access to historical profiles from architectural processing. Comparing standard TFT with \texttt{TFT + ConcatPrior} isolates the gain from injecting the four-source prior bundle into the decoder, while comparing \texttt{TFT + ConcatPrior} with THEM and its ablations isolates the contribution of multi-scale phase filtering, coverage-masked cross-attention, and residual quantile calibration.

%% ============================================================
\section{The THEM Framework}
\label{sec:method}

\begin{figure}[!htbp]
    \centering
    \includegraphics[width=\textwidth]{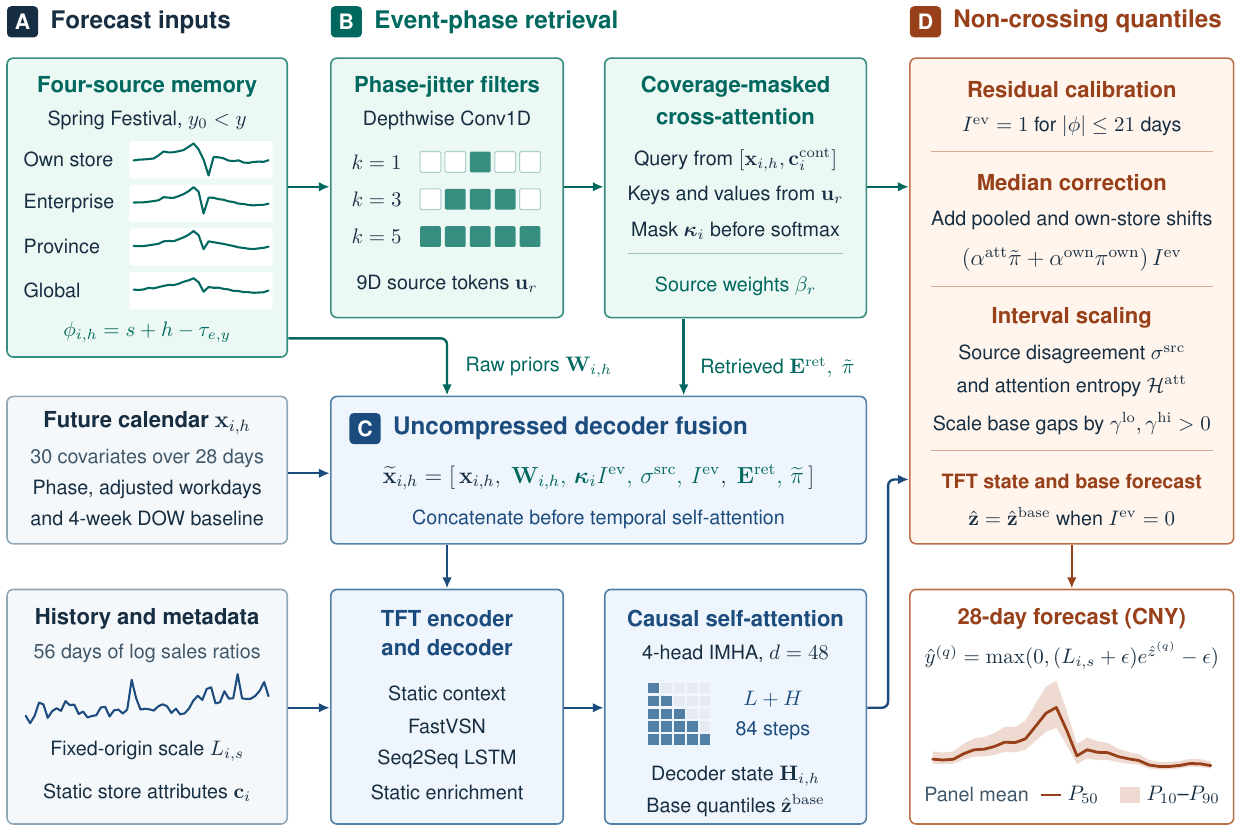}
    \caption{THEM for a forecast window around the Spring Festival. (A) Recent sales and store attributes accompany the future calendar and four historical profiles. (B) Local filters summarize neighboring phases, and attention weights the sources for each forecast day. (C) The TFT decoder receives both the original profiles and the weighted summaries. (D) A residual adjustment shifts the median and rescales the distances to the lower and upper quantiles on event days.}
    \label{fig:arch}
\end{figure}

THEM unifies short-term local dynamics with cross-year hierarchical event memory to forecast daily store revenue over a 28-day horizon (Figure~\ref{fig:arch}). The encoder processes the preceding 56 days of store activity, while the event-phase retrieval module fetches four normalized historical holiday profiles, filters neighboring phases to absorb calendar jitter, and computes context-aware source weights before temporal fusion and quantile calibration.

\subsection{Forecast Target and Scaling}
\label{sec:forecast_origin}

Let $y_{i,t}\geq 0$ denote the daily sales revenue of store $i\in\mathcal{S}$ on day $t$. At the close of day $s-1$, we predict conditional quantiles of $y_{i,s+h}$ for $h=0,\ldots,H-1$, with $H=28$ and $q\in\mathcal Q=\{0.1,0.5,0.9\}$, given historical observations, static store attributes, and known future calendar covariates through $s-1$.

The encoder consumes $L=56$ days of recent history. To normalize revenue across stores spanning different formats and sizes without future leakage, we anchor scaling to the forecast origin using the set $\mathcal O_{i,s}$ of observed days in $[s-28,s-1]$:
\begin{equation}
    L_{i,s}=\max\!\left(1,\operatorname{median}_{t\in\mathcal O_{i,s}} y_{i,t}\right),
    \qquad
    z_{i,t}=\log\frac{y_{i,t}+\epsilon}{L_{i,s}+\epsilon},
    \label{eq:origin_scale}
\end{equation}
with $\epsilon=1$. Fixing $L_{i,s}$ at the forecast origin allows every predicted quantile $\hat z^{(q)}_{i,h}$ in log-ratio space to be mapped back to raw CNY revenue via the exact observable inverse:
\begin{equation}
    \hat{y}^{(q)}_{i,s+h}=\max\!\left(0,(L_{i,s}+\epsilon)
    \exp\big(\hat z^{(q)}_{i,h}\big)-\epsilon\right).
    \label{eq:inv_map}
\end{equation}

The encoder inputs $\mathbf p_{i,t}$ comprise log revenue ratios $z_{i,t}$, log unit-volume ratios $z^{\text{qty}}_{i,t}$ (normalized by their own 28-day pre-origin median), a log unit-price proxy $z^{\text{prc}}_{i,t}=z_{i,t}-z^{\text{qty}}_{i,t}$, the 7-day lag, and 7- and 28-day causal rolling means. Continuous static attributes $\mathbf c_i^{\text{cont}}$ include log floor area and training-period log median sales and volatility; categorical attributes $\mathbf c_i^{\text{cat}}$ encode enterprise, province, city, macro-region, and urban/county tier. We augment the known future calendar covariates with a 4-week same-weekday median baseline, $d^{\text{dow}}_{i,s+h}=\operatorname{median}_{k=1,\ldots,4} z_{i,s+(h\bmod 7)-7k}$, yielding decoder covariates $\mathbf x_{i,h}\in\mathbb R^{d_x}$.

\subsection{Hierarchical Event-Phase Memory}
\label{sec:memory}

For holiday $e$ in year $y$, let $\tau_{e,y}$ be the anchor date: Lunar New Year's Day for Spring Festival (SF), May 1 for Labor Day (MD), and October 1 for National Day (ND). The event phase of target day $s+h$ is $\phi_{i,h}=s+h-\tau_{e,y}$. Matching on $\phi_{i,h}$ aligns pre-holiday buildup, festival troughs, and post-holiday rebounds across years even when solar calendar dates drift.

Each historical response is expressed relative to the store's pre-holiday sales baseline in that historical year $y_0<y$:
\begin{equation}
    \psi_{i,e,y_0}(\phi)=
    \log\frac{y_{i,\tau_{e,y_0}+\phi}}
    {\operatorname{median}_{\delta\in\mathcal B_e}y_{i,\tau_{e,y_0}+\delta}},
    \label{eq:event_curve}
\end{equation}
where the baseline window $\mathcal B_e$ spans phases $[-70,-43]$ for SF and $[-63,-36]$ for MD and ND. Let $\mathcal V_{e,y_0}$ denote stores with a positive baseline median and positive sales across $[-21,40]$; strict causality restricts eligibility to completed historical holidays satisfying $\tau_{e,y_0}+40<s$. Writing $\mathcal V=\mathcal V_{e,y_0}$ and letting $\mathcal G_{\text{ent}(i)}$ and $\mathcal G_{\text{prov}(i)}$ denote stores sharing store $i$'s enterprise and province, the four hierarchical contributor sets are
\begin{equation}
    \begin{aligned}
        \mathcal J^{\text{own}}_{i,y_0} &= \{i\}\cap\mathcal V, &
        \mathcal J^{\text{ent}}_{i,y_0} &= (\mathcal G_{\text{ent}(i)}\cap\mathcal V)\setminus\{i\},\\
        \mathcal J^{\text{prov}}_{i,y_0} &= (\mathcal G_{\text{prov}(i)}\cap\mathcal V)\setminus\{i\}, &
        \mathcal J^{\text{glob}}_{i,y_0} &= \mathcal V.
    \end{aligned}
    \label{eq:hier_sets}
\end{equation}
Enterprise and provincial peer sets exclude the target store so the network can separate store-specific history from peer consensus, while the global panel retains all qualifying stores.

For each source $r\in\{\text{own},\text{ent},\text{prov},\text{glob}\}$, let $\mathcal Y_i^r$ be the eligible historical years with nonempty $\mathcal J^r_{i,y_0}$. Within the active window $|\phi_{i,h}|\le 21$, we average first across qualifying stores in each year and then equally across eligible years:
\begin{equation}
 \pi^r_{i,h}=\frac{1}{|\mathcal Y_i^r|}\sum_{y_0\in\mathcal Y_i^r}
 \frac{\displaystyle\sum_{j\in\mathcal J^r_{i,y_0}}
 \psi_{j,e,y_0}(\phi_{i,h})}{|\mathcal J^r_{i,y_0}|}.
 \label{eq:source_profile}
\end{equation}
Equal year weighting prevents changes in store panel size from distorting multi-year averages. Missing sources are zero-filled and flagged by the availability mask $\kappa_{i,r}=\mathbb I(|\mathcal Y_i^r|>0)$. Let $I^{\text{ev}}_{i,h}=\mathbb I(|\phi_{i,h}|\le 21)$ indicate active event days, and assemble the $H\times 4$ memory matrix $\mathbf W_i$ with entries $W_{i,h,r}=\pi^r_{i,h}I^{\text{ev}}_{i,h}$. Over the available sources $\mathcal A_i=\{r:\kappa_{i,r}=1\}$, we also compute the cross-source dispersion $\sigma^{\text{src}}_{i,h}=\big(|\mathcal A_i|^{-1}\sum_{r\in\mathcal A_i}(\pi^r_{i,h}-\bar\pi^{\text{avail}}_{i,h})^2\big)^{1/2}$ on active days (and zero otherwise) to quantify disagreement across hierarchical levels.

\subsection{The Value of Phase Alignment and Peer Pooling}
\label{sec:phase_risk}

Before detailing the neural retrieval block, we analyze how calendar-date misalignment interacts with cross-store pooling in estimating a store's mean log event response $\mu_i(\phi)$ \citep{marron2015phase,bates1969combination}. Fix a holiday, a target store $i$, and a peer group $p$ excluding $i$, with stable mean profiles $\mu_i(\phi)$ and $\mu_p(\phi)$. Retrieving the same Gregorian month and day from an earlier year shifts the sampled phase by $d$ days to $\phi+d$, whereas phase matching sets $d=0$. Write the historical own-store and peer estimates as $O_d=\mu_i(\phi+d)+u_d$ and $P_d=\mu_p(\phi+d)+v_d$, where $u_d$ and $v_d$ are zero-mean disturbances with finite second moments. For a peer weight $w\in[0,1]$, the pooled estimator $T_d(w)=(1-w)O_d+wP_d$ has variance $V_d(w)$ and mean squared risk $R_d(w)=\mathbb E[(T_d(w)-\mu_i(\phi))^2]$.

\begin{proposition}[Gain from phase alignment]
\label{prop:phase_interaction}
Let $b=\mu_p(\phi)-\mu_i(\phi)$ denote peer mismatch at phase $\phi$, $\Delta_d\mu_r=\mu_r(\phi+d)-\mu_r(\phi)$ for $r\in\{i,p\}$, and $M=(1-w)\Delta_d\mu_i+w\Delta_d\mu_p$. Holding the sources and weight $w$ fixed, the risk reduction from phase alignment ($d=0$ vs.\ $d\neq 0$) is
\begin{equation}
 R_d(w)-R_0(w)=M^2+2wbM+V_d(w)-V_0(w).
 \label{eq:phase_interaction}
\end{equation}
\end{proposition}
\begin{proof}
The aligned estimator has bias $wb$, while shifting the historical date by $d$ changes its mean by $M$, giving bias $wb+M$. Subtracting the squared biases and adding the variance difference yields Equation~\eqref{eq:phase_interaction}.
\end{proof}

With own history alone ($w=0$) and equal variances, phase alignment reduces risk by $(\Delta_d\mu_i)^2$, so even a one-day timing shift across a steep pre-holiday ramp can dominate a week-long shift on a flat segment.

\begin{proposition}[Gain from borrowing across stores]
\label{prop:peer_weight}
For phase-aligned estimates ($d=0$), let $V_o=\operatorname{Var}(u_0)$, $V_p=\operatorname{Var}(v_0)$, $C=\operatorname{Cov}(u_0,v_0)$, and $D=V_o+V_p-2C+b^2$. When $D>0$, a peer weight $w\in(0,1]$ improves over own history alone if and only if $wD<2(V_o-C)$, and the risk-minimizing peer weight is
\begin{equation}
 w^\star=\min\!\left\{1,\max\!\left\{0,\frac{V_o-C}{D}\right\}\right\}.
 \label{eq:peer_optimum}
\end{equation}
\end{proposition}
\begin{proof}
Expanding the second moment of $u_0+w(v_0-u_0+b)$ gives $R_0(w)-R_0(0)=-2w(V_o-C)+w^2D$. Dividing by $w>0$ yields the improvement condition, and minimizing the quadratic over $[0,1]$ yields Equation~\eqref{eq:peer_optimum}.
\end{proof}

Two design implications follow directly from Propositions~\ref{prop:phase_interaction} and~\ref{prop:peer_weight}. First, when own-store history spans $n_i$ independent years ($V_o=\sigma_o^2/n_i$), fixed equal pooling helps newly opened stores with small $n_i$ but degrades accuracy for mature stores as $n_i$ grows or peer mismatch $b^2$ rises. Second, timing error and amplitude mismatch peak on different days: under a multiplicative profile $\mu_r(\phi)=a_r g(\phi)$, timing sensitivity scales with the slope of $g(\phi)$ on the approach to the holiday, whereas peer mismatch scales with $(a_p-a_i)^2 g(\phi)^2$ at the peak. For four overlapping hierarchical sources, the optimal combination weights therefore vary by store maturity, calendar context, and event phase---directly motivating the local filtering and context-conditioned cross-attention modules introduced next.

\subsection{Local Filtering and Source Weighting}
\label{sec:retrieval}

Even after aligning the holiday anchor date, shifting weekends and statutory adjusted workdays can displace local demand peaks by one or two days relative to prior years. To absorb this phase jitter before source weighting, we apply three multi-scale depthwise 1D convolutions independently to each column of $\mathbf W_i$ (with zero padding at window boundaries):
\begin{equation}
    C^{(k)}_{i,h,r} = b^{(k)}_r + \sum_{\delta = -\lfloor k/2 \rfloor}^{\lfloor k/2 \rfloor} \omega^{(k)}_{r, \delta}\, W_{i, h+\delta, r}, \quad k \in \{1, 3, 5\}.
    \label{eq:depthwise_conv}
\end{equation}
The $k=1$ filter preserves exact phase alignment, whereas $k=3$ and $k=5$ aggregate $\pm 1$ and $\pm 2$ neighboring phases from earlier years. Concatenating the raw and filtered responses with a learned source embedding $\mathbf e^{\text{src}}_r\in\mathbb R^4$ and availability indicator yields the 9-dimensional source token $\mathbf{u}_{i,h,r} = [W_{i,h,r},\, C^{(1)}_{i,h,r},\, C^{(3)}_{i,h,r},\, C^{(5)}_{i,h,r},\, \mathbf{e}^{\text{src}}_r,\, \kappa_{i,r}]^\top$.

For each forecast step $h$, a two-layer ELU network maps $[\mathbf x_{i,h},\mathbf c_i^{\text{cont}}]$ to a query $\mathbf q_{i,h}\in\mathbb R^{d_{\text{ret}}}$, while linear projections produce keys $\mathbf k_{i,h,r}=\mathbf P_K\mathbf u_{i,h,r}$ and values $\mathbf v_{i,h,r}=\mathbf P_V\mathbf u_{i,h,r}$ with $d_{\text{ret}}=12$. Missing sources are masked prior to softmax normalization:
\begin{equation}
    \begin{aligned}
    \beta_{i,h,r} &= \frac{\exp(\tilde{\ell}_{i,h,r})}{\sum_{r'=1}^{4}\exp(\tilde{\ell}_{i,h,r'})}\cdot I^{\text{ev}}_{i,h},\\
    \tilde{\ell}_{i,h,r} &=
    \begin{cases}
        \dfrac{\mathbf{q}_{i,h}^\top \mathbf{k}_{i,h,r}}{\sqrt{d_{\text{ret}}}}, & \text{if } \kappa_{i,r} = 1\text{ or }\sum_{r'}\kappa_{i,r'} = 0, \\
        -10^9, & \text{otherwise}.
    \end{cases}
    \end{aligned}
    \label{eq:masked_xattn}
\end{equation}
The event mask zeros all weights outside active holiday windows, while the all-missing branch prevents degenerate softmax values when a cold-start scenario lacks all sources.

The retrieval block outputs a latent representation $\mathbf E^{\text{ret}}_{i,h}$, an attention-pooled event prior $\tilde{\pi}_{i,h}$, and attention entropy $\mathcal H^{\text{att}}_{i,h}$ measuring weight dispersion across sources:
\begin{equation}
    \begin{aligned}
    \mathbf{E}^{\text{ret}}_{i,h} &= \sum_{r=1}^{4} \beta_{i,h,r}\mathbf{v}_{i,h,r}, \qquad
    \tilde{\pi}_{i,h} = \sum_{r=1}^{4} \beta_{i,h,r} W_{i,h,r}, \\
    \mathcal{H}^{\text{att}}_{i,h} &= -I^{\text{ev}}_{i,h}\sum_{r=1}^{4} \beta_{i,h,r}\log(\beta_{i,h,r} + 10^{-6}).
    \end{aligned}
    \label{eq:ret_outputs}
\end{equation}

\subsection{Temporal Fusion and Probabilistic Forecasting}
\label{sec:fusion}

Rather than compressing the four hierarchical profiles into a single bottleneck before temporal modeling, the decoder retains the raw profiles alongside their retrieved summaries:
\begin{equation}
    \tilde{\mathbf{x}}_{i,h} = \big[\mathbf{x}_{i,h},\; \mathbf{W}_{i,h},\; \boldsymbol{\kappa}_i I^{\text{ev}}_{i,h},\; \sigma^{\text{src}}_{i,h},\; I^{\text{ev}}_{i,h},\; \mathbf{E}^{\text{ret}}_{i,h},\; \tilde{\pi}_{i,h}\big].
    \label{eq:lossless_fusion}
\end{equation}
The first five blocks match the decoder inputs of \texttt{TFT + ConcatPrior}; appending $\mathbf E^{\text{ret}}_{i,h}$ and $\tilde{\pi}_{i,h}$ injects phase-filtered, context-weighted memory directly before temporal self-attention.

Following the TFT backbone \citep{lim2021temporal}, gated residual networks encode static store attributes into a representation $\mathbf s_i\in\mathbb R^d$ and static context vectors that condition variable selection networks (FastVSN), initialize the encoder--decoder LSTM states, and enrich temporal representations. Interpretable multi-head self-attention ($M=4$ heads, $d=48$) with shared values $\mathbf V$ and causal mask $\mathbf M_{\text{causal}}$ aggregates across all $L+H$ steps:
\begin{equation}
    \operatorname{IMHA}(\mathbf{Q}, \mathbf{K}, \mathbf{V}) = \left(\frac{1}{M}\sum_{m=1}^{M} \operatorname{Softmax}\!\left(\frac{\mathbf{Q}_m \mathbf{K}_m^\top}{\sqrt{d/M}} + \mathbf{M}_{\text{causal}}\right)\right) \mathbf{V} \mathbf{W}_O.
    \label{eq:imha}
\end{equation}
A linear head projects the decoder state $\mathbf H_{i,h}$ into a base median $\hat z^{\text{base},(0.5)}_{i,h}$ and softplus-positive lower and upper spacings $\Delta^{\text{lo}}_{i,h}, \Delta^{\text{hi}}_{i,h} \ge 10^{-4}$.

\noindent\emph{Event-day residual calibration.}
To refine sharp holiday peaks and widen uncertainty bands when hierarchical sources disagree, a two-layer ELU calibration head $\operatorname{MLP}_{\text{cal}}(\mathbf g_{i,h})\in\mathbb R^4$ takes the context vector $\mathbf g_{i,h}=[\mathbf H_{i,h},\mathbf s_i,\tilde{\pi}_{i,h},\pi^{\text{own}}_{i,h},\sigma^{\text{src}}_{i,h},\mathcal H^{\text{att}}_{i,h},I^{\text{ev}}_{i,h},\bar{\kappa}_i,|\tilde{\pi}_{i,h}|]^\top$ (with $\bar\kappa_i=\frac{1}{4}\sum_r\kappa_{i,r}$ and $\pi^{\text{own}}_{i,h}=0$ when unavailable or outside event days). Its final layer is zero-initialized so training starts from the unmodified base forecast. The first two outputs pass through $\tanh(\cdot)$ to produce bounded median weights $\alpha^{\text{att}}_{i,h},\alpha^{\text{own}}_{i,h}\in(-1,1)$, and the remaining two pass through $\operatorname{softplus}(x+0.5413)$ to yield positive interval multipliers $\gamma^{\text{lo}}_{i,h},\gamma^{\text{hi}}_{i,h}$ initialized near unity:
\begin{equation}
    \begin{aligned}
    \hat{z}^{(0.5)}_{i,h} &= \hat{z}^{\text{base},(0.5)}_{i,h} + \big(\alpha^{\text{att}}_{i,h}\tilde{\pi}_{i,h} + \alpha^{\text{own}}_{i,h}\pi^{\text{own}}_{i,h}\big) I^{\text{ev}}_{i,h}, \\
    \hat{z}^{(0.1)}_{i,h} &= \hat{z}^{(0.5)}_{i,h} - \Delta^{\text{lo}}_{i,h}\big(1 + I^{\text{ev}}_{i,h}(\gamma^{\text{lo}}_{i,h} - 1)\big), \\
    \hat{z}^{(0.9)}_{i,h} &= \hat{z}^{(0.5)}_{i,h} + \Delta^{\text{hi}}_{i,h}\big(1 + I^{\text{ev}}_{i,h}(\gamma^{\text{hi}}_{i,h} - 1)\big).
    \end{aligned}
    \label{eq:residual_calib}
\end{equation}
Because both spacings remain strictly positive and the inverse mapping~\eqref{eq:inv_map} is monotone, predicted revenue quantiles are guaranteed non-crossing ($0\le \hat y^{(0.1)}_{i,s+h}\le \hat y^{(0.5)}_{i,s+h}\le \hat y^{(0.9)}_{i,s+h}$) on every step, while reducing identically to the base head on non-event days ($I^{\text{ev}}_{i,h}=0$).

\noindent\emph{Training objective.}
All parameters $\Theta$ are trained end-to-end by minimizing the weighted multi-horizon pinball loss \citep{koenker1978regression,gneiting2007strictly}:
\begin{equation}
    \mathcal{L}(\Theta) = \frac{\sum_{(i,s)} w_{i,s} \sum_{h=0}^{H-1} m_{i,s+h}\frac{1}{|\mathcal{Q}|} \sum_{q \in \mathcal{Q}} \rho_q\!\left(z_{i,s+h} - \hat{z}^{(q)}_{i,h}\right)}{\sum_{i,s,h} w_{i,s} m_{i,s+h}},
    \label{eq:pinball_obj}
\end{equation}
where $\rho_q(u)=\max(qu,(q-1)u)$, $m_{i,s+h}$ flags observed targets, and $w_{i,s}$ reweights subsampled normal training windows. Under asymmetric underprediction and overprediction unit costs $(c_u, c_o)$, the revenue mismatch penalty $c_u(Y-a)_+ + c_o(a-Y)_+ = (c_u+c_o)\rho_{q^\star}(Y-a)$ aligns directly with the $q^\star=c_u/(c_u+c_o)$ quantile; we use $c_u/c_o=9$ ($q^\star=0.9$) in Section~\ref{sec:exp} as an inventory-aligned evaluation proxy.

%% ============================================================
\section{Empirical Evaluation}
\label{sec:exp}

\subsection{Industrial Multi-Store Panel and Strict Zero-Leakage Protocol}
We evaluate THEM on a multi-year daily transaction panel covering 3,971 physical retail stores across 94 retail enterprises, 28 provinces, and 124 cities in China, spanning 2,027 consecutive days from January 1, 2021 to July 20, 2026 (4,328,153 store-day records totaling $148.86$ billion CNY in revenue). Every store-day record is aligned against official Chinese statutory holiday and adjusted-workday schedules, capturing Spring Festival, Labor Day, National Day, month boundaries, consecutive rest/workday run lengths, and major retail promotional dates. (As verified in Appendix~\ref{app:solar}, adding the 24 Chinese solar terms yields no out-of-sample accuracy gain beyond these day-of-year harmonics and holiday indicators, so they are excluded from the feature set.)

Table~\ref{tab:dataset} summarizes the panel and chronological splitting protocol. Sliding windows of length $L + H = 84$ days are generated with a 7-day stride for stores with at least 42 observed encoder days, at least 14 observed days in the 28 days before the forecast origin (ensuring a reliable scale $L_{i,s}$), and complete 28-day targets. A strict 28-day embargo separates adjacent splits so no target date overlaps across partitions. The training split (Fit) contains all windows ending on or before December 31, 2023 ($s \le \text{2023-12-04}$; 157,990 windows, retaining all event windows and a 25\% stratified sample of normal windows reweighted via $w_{i,s}$). The validation split (Val) includes all un-subsampled windows spanning January 1 to December 31, 2024 (102,251 windows). The out-of-sample test split (Test) comprises all un-subsampled windows starting on or after January 1, 2025 through July 20, 2026 (104,638 windows across $N=1,769$ active stores, totaling $2,929,864$ evaluated store-day predictions across five holiday occurrences: SF 2025, MD 2025, ND 2025, SF 2026, and MD 2026). Automated integrity checks verified five invariants across all splits: zero target-date overlap across Fit/Val/Test, exact agreement between $L_{i,s}$ and pre-origin 28-day medians across 2,000 sampled windows, exact match ($<0.01$ CNY) against raw transaction records, exact zeroing of $\mathbf{W}_i$ outside $|\phi| \le 21$, and quantile monotonicity ($0 \le \hat{y}^{(0.1)} \le \hat{y}^{(0.5)} \le \hat{y}^{(0.9)}$) on every batch.

\begin{table}[!htbp]
\centering\footnotesize
\caption{Summary of the multi-store Chinese retail panel and strict zero-leakage evaluation protocol. A 28-day embargo separates adjacent chronological splits so no target date in a training or validation window overlaps the subsequent split.}
\label{tab:dataset}
\fontsize{9}{11}\selectfont
\begin{tabularx}{\textwidth}{lX}
\toprule
Attribute & Specification \\
\midrule
Panel coverage & 3,971 physical stores across 94 retail enterprises, 28 provinces, and 124 cities \\
Observation period & 2021-01-01 to 2026-07-20 (2,027 calendar days; 4,328,153 store-day records) \\
Lookback / horizon & $L = 56$ days encoder / $H = 28$ days multi-horizon decoder (stride 7 days) \\
Training split (Fit) & Target end $\le$ 2023-12-31 (157,990 windows: 130,673 event, 27,317 normal) \\
Validation split (Val) & 2024-01-01 to 2024-12-31 (102,251 windows: 69,486 event, 32,765 normal) \\
Out-of-sample test & Start $\ge$ 2025-01-01 (104,638 windows; 1,769 active stores; 2.93M store-days) \\
Major holiday families & Spring Festival (6 yrs), Labor Day (6 yrs), and National Day (5 yrs) \\
Exogenous covariates & 30 calendar features: DOW, DOY harmonics, statutory holidays, adjusted workdays, consecutive rest/work runs, and retail events \\
\bottomrule
\end{tabularx}
\end{table}

\begin{figure}[!htbp]
    \centering
    \includegraphics[width=0.86\textwidth]{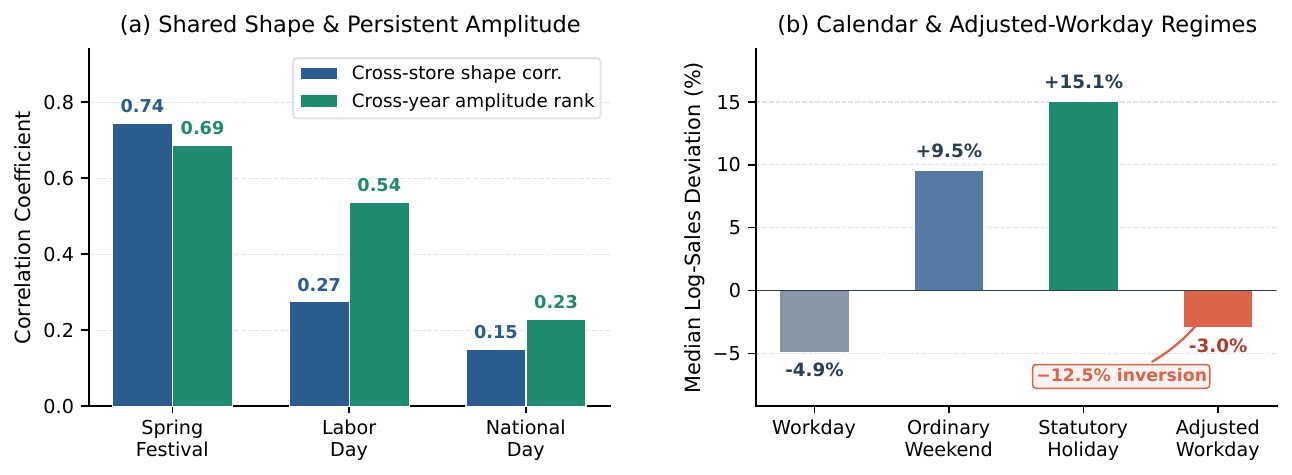}
    \caption{Empirical demand characteristics on the pre-test retail panel: (a) mean cross-store shape correlation and cross-year store amplitude Spearman rank persistence across major holiday families; (b) median log-sales deviation across Chinese calendar regimes, illustrating the $-12.5\%$ adjusted-workday inversion relative to ordinary weekends.}
    \label{fig:motiv}
\end{figure}

Figure~\ref{fig:motiv} summarizes the empirical demand structure measured strictly prior to the test split. Figure~\ref{fig:motiv}a shows strong cross-store shape coherence during the Spring Festival (centered correlation $0.74$) alongside persistent store-level amplitude ordering across years (mean Spearman $\rho = 0.69$ for SF and $0.54$ for MD). Figure~\ref{fig:motiv}b highlights the $-12.5\%$ demand inversion on statutory adjusted workdays ($-3.0\%$ median log deviation) relative to ordinary weekends ($+9.5\%$) and statutory holidays ($+15.1\%$).

\subsection{Benchmark Suite, Evaluation Metrics, and Statistical Testing Protocol}
We compare THEM against seven core forecasting benchmarks and three controlled architectural ablations ($K=11$ models in the store-level MCB comparison), plus two closed-form linear holiday-regression baselines (\texttt{RegAR-Calendar} and \texttt{RegAR-Calendar + Priors}, using 56-day sales lags, 30 calendar regressors, static store attributes, and 2024 validation-calibrated split-conformal quantiles) reported in Table~\ref{tab:main} as statistical reference points. All neural models share the same 30-dimensional calendar covariates, 4-week same-DOW baselines, static store attributes, fixed-origin log-ratio targets, AdamW optimizer, cosine learning-rate schedule, batch size, and 3-seed training budget ($\{0, 1, 2\}$), as listed in Table~\ref{tab:hyperparams}.

Among non-neural baselines, Seasonal Naive (DOW) takes the 4-week same-weekday median in causal ratio space rescaled by $L_{i,s}$, and LightGBM + Priors uses LightGBM v4.7.0 \citep{ke2017lightgbm,makridakis2022m5} (500 trees, 63 leaves, trained separately for $q \in \{0.1, 0.5, 0.9\}$) with the same four-source event priors $\mathbf{W}_{i,h}$, calendar features, lag summaries, and store attributes. The five exogenous-aware deep learning benchmarks cover distinct modeling families: DeepAR \citep{salinas2020deepar} (two-layer LSTM, $d=64$), N-BEATSx \citep{olivares2023neural} (polynomial trend, harmonic seasonality, and two exogenous stacks, $d=128$), TiDE \citep{das2023long} (dense residual MLP encoder--decoder, $d=128$), TimeXer \citep{wang2024timexer} ($d=64$, 7-day patches, 4 heads, coupling endogenous patch attention with exogenous cross-attention), and standard TFT \citep{lim2021temporal} ($d=48$, 4 heads, matching THEM's backbone dimensions). Three identical-input ablations isolate THEM's retrieval design: \texttt{TFT + ConcatPrior} appends the 10-dimensional prior bundle $[\mathbf{W}_{i,h}, \boldsymbol{\kappa}_i I^{\text{ev}}_{i,h}, \sigma^{\text{src}}_{i,h}, I^{\text{ev}}_{i,h}]$ directly to TFT's decoder without convolutions, cross-attention, or residual calibration; \texttt{THEM (w/o Phase Conv)} disables the $k \in \{1,3,5\}$ depthwise convolutions; and \texttt{THEM (w/o Cross-Attn)} replaces learned coverage-masked cross-attention with uniform coverage-weighted averaging.

\begin{table}[!htbp]
\centering\footnotesize
\caption{Shared training protocol and architecture hyperparameters across all forecasting models.}
\label{tab:hyperparams}
\fontsize{9}{11}\selectfont
\begin{tabularx}{\textwidth}{llX}
\toprule
Category & Parameter & Configuration \\
\midrule
Optimization & Optimizer / Weight decay & AdamW / $5 \times 10^{-4}$ \\
 & Learning rate schedule & Cosine annealing (peak $1.5 \times 10^{-3}$, 10\% linear warmup) \\
 & Batch / Epochs / Seeds & 512 / 10 epochs (best validation checkpoint) / 3 seeds $\{0, 1, 2\}$ \\
 & Training objective & Multi-horizon Quantile (Pinball) Loss, $q \in \{0.1, 0.5, 0.9\}$ \\
 & Gradient clipping & Global $L_2$ norm $\le 1.0$ \\
\midrule
THEM & Hidden dim $d$ / Heads & $d = 48$ / 4 interpretable multi-head attention heads \\
 & Multi-scale phase kernels & Depthwise 1D convolutions, $k \in \{1, 3, 5\}$ \\
 & Retrieval dim $d_{\text{ret}}$ & 12 (coverage-masked cross-attention over 4 hierarchical sources) \\
 & Dropout & 0.15 across GRN, attention, and residual calibration heads \\
\midrule
Benchmarks & DeepAR / TimeXer & LSTM ($d=64$, 2 layers) / Patch len 7 ($d=64$, 4 heads, 2 layers) \\
 & N-BEATSx / TiDE & Trend + Seasonality + 2 Exog stacks ($d=128$) / Residual MLP ($d=128$) \\
 & LightGBM (v4.7.0) & 500 trees, 63 leaves, $\text{lr}=0.05$, subsample 0.8 (one model per quantile) \\
\bottomrule
\end{tabularx}
\end{table}

Indexing the 104,638 out-of-sample test windows by $w \in \mathcal{T}$ with observed currency revenue $y_{w,h}$ and predicted quantile $\hat{y}^{(q)}_{w,h}$, we evaluate point and probabilistic accuracy with four scale-consistent metrics:
\begin{align}
    \text{WAPE} &= \frac{\sum_{w \in \mathcal{T}} \sum_{h=0}^{H-1} \big|y_{w,h} - \hat{y}^{(0.5)}_{w,h}\big|}{\sum_{w \in \mathcal{T}} \sum_{h=0}^{H-1} y_{w,h}}, \label{eq:wape} \\
    \text{MASE} &= \operatorname{median}_{w \in \mathcal{T}}\!\left(\frac{\frac{1}{H}\sum_{h=0}^{H-1} |y_{w,h} - \hat{y}^{(0.5)}_{w,h}|}{\frac{1}{L-1}\sum_{\tau=s_w-L+1}^{s_w-1} |y_{i_w,\tau} - y_{i_w,\tau-1}|}\right), \label{eq:mase} \\
    \text{WRMSSE} &= \sum_{w \in \mathcal{T}} \omega_w \sqrt{\frac{\frac{1}{H}\sum_{h=0}^{H-1} \big(y_{w,h} - \hat{y}^{(0.5)}_{w,h}\big)^2}{\frac{1}{L-1}\sum_{\tau=s_w-L+1}^{s_w-1} (y_{i_w,\tau} - y_{i_w,\tau-1})^2}}, \label{eq:wrmsse} \\
    \text{Pinball}_q &= \frac{2 \sum_{w \in \mathcal{T}} \sum_{h=0}^{H-1} \rho_q\!\big(y_{w,h} - \hat{y}^{(q)}_{w,h}\big)}{\sum_{w \in \mathcal{T}} \sum_{h=0}^{H-1} y_{w,h}}, \label{eq:pinball}
\end{align}
where $\omega_w = (\sum_h y_{w,h}) / (\sum_{w',h} y_{w',h})$ weights windows by revenue volume \citep{makridakis2022m5}. Probabilistic accuracy is summarized by $\text{Mean Pinball} = \frac{1}{3}(\text{Pinball}_{0.1} + \text{Pinball}_{0.5} + \text{Pinball}_{0.9})$ (a WSPL proxy \citep{makridakis2022m5uncertainty}) and empirical 80\% interval coverage $\text{Cov.\ 80\%} = \operatorname{mean}(\mathbb{I}(\hat{y}^{(0.1)}_{w,h} \le y_{w,h} \le \hat{y}^{(0.9)}_{w,h}))$. Setting unit overage cost $c_o=1$ and underage cost $c_u=9$ ($\text{CR}=0.90$) yields the sales-normalized event Newsvendor mismatch cost $\text{NV-Cost (CR=0.9)} = 5 \cdot \text{Pinball}^{\text{event}}_{0.9}$. Event-window WAPE is computed on the 63,182 test windows intersecting $|\phi| \le 21$, and normal-window WAPE on the remaining 41,456 windows.

To assess statistical significance across the $N = 1,769$ active test stores without normality assumptions \citep{diebold1995comparing,koning2005m3,giacomini2006tests}, we compute each store's 3-seed mean WAPE across all $K=11$ models and run: (i) the omnibus Friedman rank test followed by the Nemenyi Multiple Comparisons with the Best (MCB) test at $\alpha = 0.05$, with critical distance $\text{CD}_{95} = q^{\text{SR}}_{0.05, K}\sqrt{K(K+1)/(12N)}$ ($q^{\text{SR}}_{0.05, 11} = 4.552 \Rightarrow \text{CD}_{95} = 0.359$); (ii) paired Wilcoxon signed-rank tests; and (iii) 2,000-replicate store-level nonparametric bootstrap 95\% confidence intervals.

\subsection{Main Comparative Forecasting Performance}
\begin{figure}[!htbp]
    \centering
    \includegraphics[width=\textwidth]{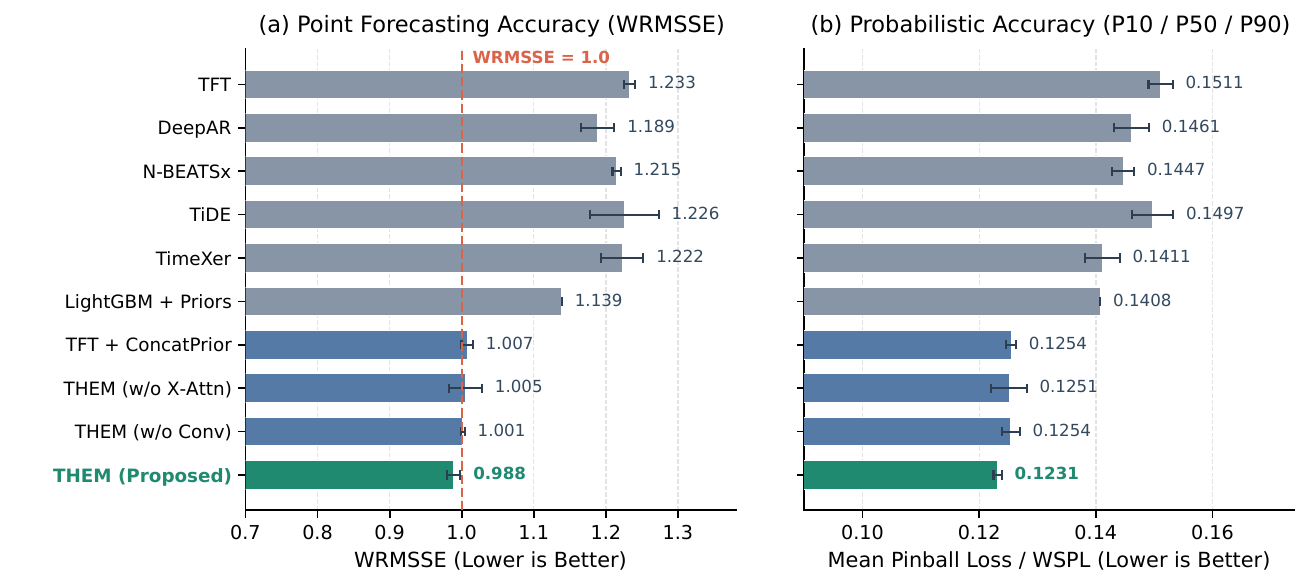}
    \caption{Three-seed out-of-sample comparison across all ten probabilistic models on 104,638 test windows: (a) M5-style revenue-weighted WRMSSE, where THEM achieves $\text{WRMSSE} = 0.9885$; (b) Mean Pinball Loss (WSPL) across $q \in \{0.1, 0.5, 0.9\}$. Error bars indicate $\pm 1$ standard deviation across random seeds.}
    \label{fig:main_comp}
\end{figure}

Table~\ref{tab:main} and Figure~\ref{fig:main_comp} summarize out-of-sample accuracy across all 104,638 test windows. Among neural baselines without cross-year event retrieval, TimeXer ($0.1996$ WAPE) improves over TiDE ($0.2045$), N-BEATSx ($0.2051$), DeepAR ($0.2068$), and standard TFT ($0.2122$), reflecting its exogenous cross-attention mechanism. LightGBM + Priors, given the same four-source event profiles, reaches $0.1954$ WAPE and $1.1390$ WRMSSE. THEM reduces overall WAPE to $0.1751 \pm 0.0008$---a $17.5\%$ error reduction over standard TFT, $15.3\%$ over DeepAR, $14.6\%$ over N-BEATSx, $14.4\%$ over TiDE, $12.3\%$ over TimeXer, and $10.4\%$ over LightGBM + Priors. On the 41,456 non-event normal windows ($I^{\text{ev}}_{i,h}=0$), THEM ($0.1608$), \texttt{TFT + ConcatPrior} ($0.1605$), \texttt{w/o Phase Conv} ($0.1603$), and LightGBM ($0.1627$) perform virtually identically, confirming that the retrieval pathway improves holiday forecasting without hurting ordinary-day accuracy.

Squared-error sensitivity during holiday peaks pushes every external baseline above unity on revenue-weighted WRMSSE ($\text{WRMSSE} \in [1.1390, 1.2329]$), whereas THEM reaches $0.9885 \pm 0.0095$ ($-13.2\%$ vs.\ LightGBM and $-19.8\%$ vs.\ TFT) alongside the lowest median MASE ($0.7182$). On probabilistic accuracy, THEM obtains the lowest Mean Pinball Loss ($0.1231 \pm 0.0007$, $-12.6\%$ vs.\ LightGBM and $-18.5\%$ vs.\ TFT) with 80\% interval coverage at $79.3\%$ (within $0.7$ percentage points of nominal calibration). Under high-service-level event replenishment ($\text{CR}=0.90$), THEM lowers expected Newsvendor mismatch cost to $0.6503 \pm 0.0103$, reducing cost by $23.8\%$ relative to LightGBM ($0.8533$) and TFT ($0.8532$) and by $22.3\%$ relative to TimeXer ($0.8367$). Across three random seeds, THEM also achieves the lowest seed variance ($\pm 0.0008$ on WAPE and $\pm 0.0007$ on Mean Pinball Loss, more than $3.5\times$ smaller than DeepAR, N-BEATSx, TiDE, and TimeXer).

\begin{table}[!htbp]
\centering\footnotesize
\caption{Main out-of-sample forecasting performance across 104,638 test windows (1,769 active stores, January 2025 to July 2026). Neural models report mean\,$\mathord{\pm}$\,std across 3 random seeds; closed-form linear holiday regressions (\texttt{RegAR-Calendar}) are included as econometric reference baselines outside the $K=11$ MCB rank comparison. Best in \textbf{bold}; second best \underline{underlined}.}
\label{tab:main}
\setlength{\tabcolsep}{2.8pt}
\renewcommand{\arraystretch}{1.12}
\resizebox{\textwidth}{!}{%
\begin{tabular}{lcccccccc}
\toprule
Model & \shortstack{Overall\\WAPE} & \shortstack{Event\\WAPE} & WRMSSE & MASE & Mean Pinball & \shortstack{Cov.\\80\%} & \shortstack{NV-Cost\\(CR=0.9)} & \shortstack{MCB\\Rank} \\
\midrule
Seasonal Naive (DOW) & 0.2756 & 0.3258 & 1.5609 & 0.8802 & -- & -- & -- & 10.38 \\
RegAR-Calendar (Linear AR) & 0.2496 & 0.2911 & 1.4839 & 0.8295 & 0.1854 & 79.5\% & 1.2546 & -- \\
RegAR-Calendar + Priors & 0.2337 & 0.2667 & 1.3656 & 0.8220 & 0.1705 & 80.1\% & 1.0641 & -- \\
TFT~\citep{lim2021temporal} & 0.2122\,$\mathord{\pm}$\,0.0015 & 0.2376\,$\mathord{\pm}$\,0.0033 & 1.2329\,$\mathord{\pm}$\,0.0079 & 0.7510 & 0.1511\,$\mathord{\pm}$\,0.0021 & 78.6\% & 0.8532\,$\mathord{\pm}$\,0.0059 & 7.83 \\
DeepAR~\citep{salinas2020deepar} & 0.2068\,$\mathord{\pm}$\,0.0044 & 0.2299\,$\mathord{\pm}$\,0.0055 & 1.1887\,$\mathord{\pm}$\,0.0230 & 0.7469 & 0.1461\,$\mathord{\pm}$\,0.0030 & 78.2\% & 0.8019\,$\mathord{\pm}$\,0.0080 & 7.15 \\
N-BEATSx~\citep{olivares2023neural} & 0.2051\,$\mathord{\pm}$\,0.0031 & 0.2252\,$\mathord{\pm}$\,0.0052 & 1.2149\,$\mathord{\pm}$\,0.0057 & 0.7684 & 0.1447\,$\mathord{\pm}$\,0.0019 & 79.4\% & 0.8259\,$\mathord{\pm}$\,0.0146 & 7.55 \\
TiDE~\citep{das2023long} & 0.2045\,$\mathord{\pm}$\,0.0051 & 0.2216\,$\mathord{\pm}$\,0.0060 & 1.2259\,$\mathord{\pm}$\,0.0474 & 0.7835 & 0.1497\,$\mathord{\pm}$\,0.0036 & 77.8\% & 0.8552\,$\mathord{\pm}$\,0.0338 & 8.10 \\
TimeXer~\citep{wang2024timexer} & 0.1996\,$\mathord{\pm}$\,0.0030 & 0.2198\,$\mathord{\pm}$\,0.0044 & 1.2224\,$\mathord{\pm}$\,0.0295 & 0.7344 & 0.1411\,$\mathord{\pm}$\,0.0030 & 80.3\% & 0.8367\,$\mathord{\pm}$\,0.0465 & 6.11 \\
LightGBM + Priors (M5 Champ.) & 0.1954 & 0.2142 & 1.1390 & 0.7402 & 0.1408 & 78.4\% & 0.8533 & 5.78 \\
TFT + ConcatPrior & 0.1779\,$\mathord{\pm}$\,0.0012 & 0.1879\,$\mathord{\pm}$\,0.0019 & 1.0075\,$\mathord{\pm}$\,0.0079 & 0.7207 & 0.1254\,$\mathord{\pm}$\,0.0008 & 78.3\% & \underline{0.6620\,$\mathord{\pm}$\,0.0040} & 3.48 \\
THEM (w/o Cross-Attn) & \underline{0.1773\,$\mathord{\pm}$\,0.0035} & \underline{0.1862\,$\mathord{\pm}$\,0.0039} & 1.0053\,$\mathord{\pm}$\,0.0227 & 0.7210 & \underline{0.1251\,$\mathord{\pm}$\,0.0030} & 80.2\% & 0.6646\,$\mathord{\pm}$\,0.0280 & 3.56 \\
THEM (w/o Phase Conv) & 0.1779\,$\mathord{\pm}$\,0.0026 & 0.1880\,$\mathord{\pm}$\,0.0021 & \underline{1.0014\,$\mathord{\pm}$\,0.0026} & \underline{0.7198} & 0.1254\,$\mathord{\pm}$\,0.0015 & 79.0\% & 0.6656\,$\mathord{\pm}$\,0.0039 & \underline{3.37} \\
THEM (Proposed) & \textbf{0.1751\,$\mathord{\pm}$\,0.0008} & \textbf{0.1833\,$\mathord{\pm}$\,0.0017} & \textbf{0.9885\,$\mathord{\pm}$\,0.0095} & \textbf{0.7182} & \textbf{0.1231\,$\mathord{\pm}$\,0.0007} & 79.3\% & \textbf{0.6503\,$\mathord{\pm}$\,0.0103} & \textbf{2.70} \\
\bottomrule
\end{tabular}}
\end{table}

\subsection{Multi-Horizon and Holiday-Family Dynamics}
\begin{figure}[!htbp]
    \centering
    \includegraphics[width=\textwidth]{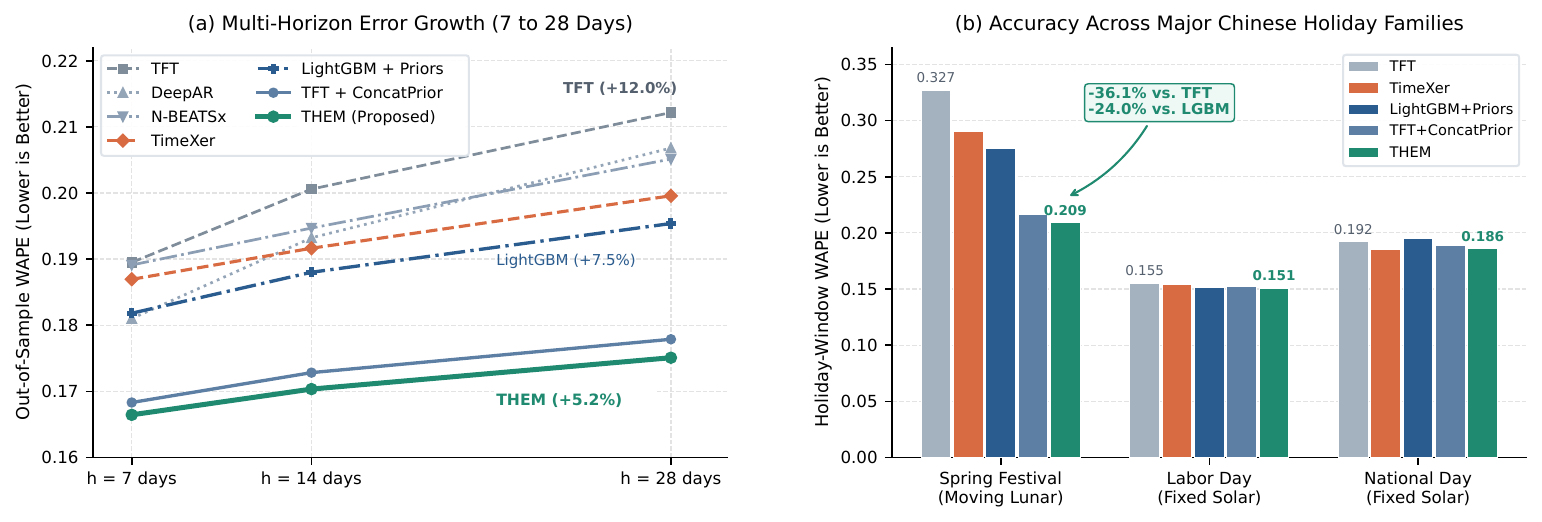}
    \caption{Multi-horizon and holiday-family out-of-sample WAPE across 104,638 test windows: (a) error growth trajectories from $h=7$ to $h=28$ days; (b) accuracy comparison across China's moving lunar Spring Festival and fixed-date Labor Day and National Day holidays.}
    \label{fig:horizon_holiday}
\end{figure}

Table~\ref{tab:horizon_holiday} and Figure~\ref{fig:horizon_holiday} break down WAPE across short ($h=7$), medium ($h=14$), and full ($h=28$) forecast horizons and across China's three major holiday families. Without cross-year event memory, error accumulates quickly with lead time: DeepAR degrades by $+14.3\%$ from $h=7$ ($0.1810$) to $h=28$ ($0.2068$), and standard TFT degrades by $+12.0\%$ ($0.1895 \to 0.2122$). Anchoring distant forecast steps to phase-aligned historical profiles limits THEM's 7-to-28-day error growth to $+5.2\%$ ($0.1665 \to 0.1703 \to 0.1751$), giving the lowest WAPE at every horizon.

\begin{table}[!htbp]
\centering\footnotesize
\caption{Point forecasting accuracy (WAPE) decomposed by forecast horizon ($h=7, 14, 28$ days) and major Chinese holiday events (Spring Festival, Labor Day, National Day). Best in \textbf{bold}; second best \underline{underlined}.}
\label{tab:horizon_holiday}
\setlength{\tabcolsep}{5pt}
\renewcommand{\arraystretch}{1.13}
\begin{tabular*}{\textwidth}{@{\extracolsep{\fill}}lcccccc}
\toprule
 & \multicolumn{3}{c}{Forecast Horizon} & \multicolumn{3}{c}{Major Holidays} \\
\cmidrule(lr){2-4}\cmidrule(lr){5-7}
Model & $h=7$ & $h=14$ & $h=28$ & Spring Fest. & Labor Day & National Day \\
\midrule
Seasonal Naive (DOW) & 0.2576 & 0.2661 & 0.2756 & 0.4891 & 0.1798 & 0.2351 \\
TFT~\citep{lim2021temporal} & 0.1895 & 0.2006 & 0.2122 & 0.3270 & 0.1553 & 0.1922 \\
DeepAR~\citep{salinas2020deepar} & 0.1810 & 0.1932 & 0.2068 & 0.3084 & 0.1552 & 0.1937 \\
N-BEATSx~\citep{olivares2023neural} & 0.1891 & 0.1947 & 0.2051 & 0.2839 & 0.1659 & 0.2045 \\
TiDE~\citep{das2023long} & 0.1874 & 0.1954 & 0.2045 & 0.2688 & 0.1726 & 0.2072 \\
TimeXer~\citep{wang2024timexer} & 0.1869 & 0.1916 & 0.1996 & 0.2903 & 0.1541 & \textbf{0.1853} \\
LightGBM + Priors (M5 Champ.) & 0.1818 & 0.1880 & 0.1954 & 0.2753 & \underline{0.1511} & 0.1947 \\
TFT + ConcatPrior & \underline{0.1683} & 0.1728 & 0.1779 & 0.2163 & 0.1527 & 0.1889 \\
THEM (w/o Cross-Attn) & 0.1698 & \underline{0.1728} & \underline{0.1773} & \underline{0.2133} & 0.1531 & 0.1863 \\
THEM (w/o Phase Conv) & 0.1690 & 0.1729 & 0.1779 & 0.2167 & 0.1531 & 0.1881 \\
THEM (Proposed) & \textbf{0.1665} & \textbf{0.1703} & \textbf{0.1751} & \textbf{0.2091} & \textbf{0.1506} & \underline{0.1857} \\
\bottomrule
\end{tabular*}
\end{table}

Holiday-family stratification shows where event-phase retrieval matters most. On fixed-date solar holidays, day-of-year harmonics remain aligned across years: THEM leads Labor Day ($0.1506$), while TimeXer ($0.1853$) edges out THEM ($0.1857$) by $0.0004$ on National Day. During the moving \textbf{Spring Festival}---which shifted by 19 calendar days between 2025 (January 29) and 2026 (February 17)---harmonic encodings lose phase alignment, producing large error spikes in standard TFT ($0.3270$), DeepAR ($0.3084$), TimeXer ($0.2903$), N-BEATSx ($0.2839$), and LightGBM + Priors ($0.2753$). THEM cuts Spring Festival WAPE to $0.2091$, outperforming TFT by $36.1\%$, TimeXer by $28.0\%$, and LightGBM + Priors by $24.0\%$.

\subsection{Architectural Ablations, Statistical Significance, and Signal Decomposition}
\begin{figure}[!htbp]
    \centering
    \includegraphics[width=\textwidth]{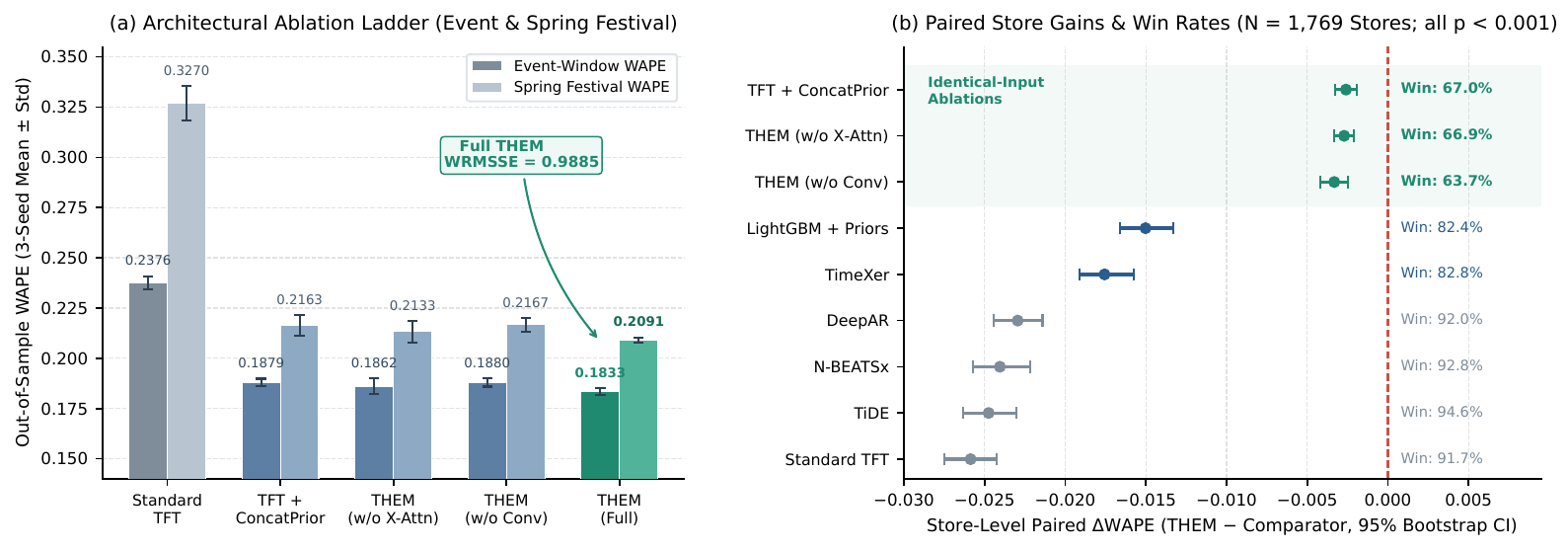}
    \caption{Architectural ablation and store-level paired gain analysis across $N = 1,769$ active test stores: (a) stepwise ablation ladder on Event-Window WAPE and Spring Festival WAPE (3-seed mean $\pm 1$ std); (b) store-level paired $\Delta\text{WAPE}$ (THEM minus comparator) with 2,000-replicate 95\% nonparametric bootstrap confidence intervals and store win rates.}
    \label{fig:ablation}
\end{figure}

\begin{figure}[!htbp]
    \centering
    \includegraphics[width=\textwidth]{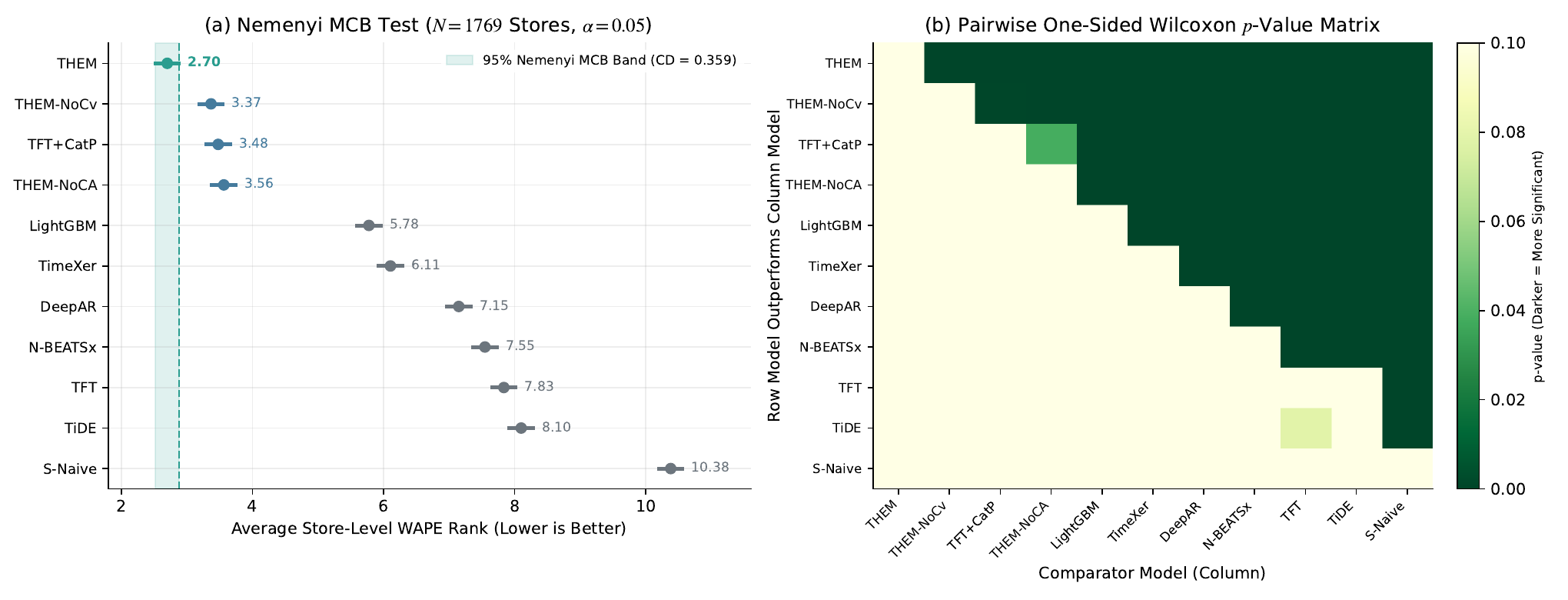}
    \caption{Store-level statistical significance across $N = 1,769$ active test stores (3-seed pooled store WAPE): (a) Friedman--Nemenyi MCB average ranks with 95\% critical distance ($\text{CD}_{95} = 0.359$; Friedman $\chi^2(10) = 9{,}780.4$, $p < 0.001$), where THEM ranks first with no interval overlap against any competitor; (b) $11 \times 11$ pairwise one-sided Wilcoxon $p$-value matrix.}
    \label{fig:sig}
\end{figure}

To separate the benefit of providing historical event profiles from the architectural contribution of THEM, Tables~\ref{tab:main}--\ref{tab:significance} and Figures~\ref{fig:ablation}--\ref{fig:sig} compare THEM against three identical-input ablations. Appending the 10-dimensional prior bundle directly to TFT's decoder (\texttt{TFT + ConcatPrior}) reduces WAPE from $0.2122$ to $0.1779$, demonstrating the value of causal four-source event memory. Adding multi-scale phase filtering, coverage-masked cross-attention, and residual calibration in THEM yields further consistent gains: overall WAPE drops from $0.1779$ to $0.1751$, event WAPE from $0.1879$ to $0.1833$, Spring Festival WAPE from $0.2163$ to $0.2091$, WRMSSE from $1.0075$ to $0.9885$, Mean Pinball from $0.1254$ to $0.1231$, and Newsvendor cost from $0.6620$ to $0.6503$. Across the 1,769 active test stores, THEM outperforms \texttt{TFT + ConcatPrior} on $67.0\%$ of stores (paired Wilcoxon $p < 0.001$; 95\% bootstrap CI $[-0.0033, -0.0019]$).

Disabling individual components within the retrieval block degrades accuracy and stability. Removing the $k \in \{1,3,5\}$ depthwise phase-jitter convolutions (\texttt{w/o Phase Conv}) increases overall WAPE from $0.1751$ to $0.1779$, Spring Festival WAPE from $0.2091$ to $0.2167$ ($+3.6\%$), and WRMSSE to $1.0014$, underperforming full THEM on $63.7\%$ of stores ($p < 0.001$); local receptive fields are therefore needed to absorb $\pm 1$--$2$ day shifts from weekday and adjusted-workday rearrangements. Replacing coverage-masked cross-attention with uniform coverage averaging (\texttt{w/o Cross-Attn}) increases WAPE to $0.1773$, expands cross-seed WAPE standard deviation by $4.4\times$ ($\pm 0.0035$ vs.\ $\pm 0.0008$) and Newsvendor cost standard deviation by $2.7\times$ ($\pm 0.0280$ vs.\ $\pm 0.0103$), and trails full THEM on $66.9\%$ of stores (\mbox{$p < 0.001$}). Context-dependent source weighting thus improves both point/probabilistic accuracy and training stability.

\begin{table}[!htbp]
\centering\footnotesize
\caption{Store-level statistical significance of \texttt{THEM} against every benchmark and ablation across $N=1,769$ active test stores (3-seed pooled store WAPE). Mean $\Delta\text{WAPE}$ is the unweighted cross-store average (whereas Table~\ref{tab:main} reports revenue-weighted aggregate WAPE); negative values favor \texttt{THEM}. All 95\% bootstrap CIs are strictly negative and all paired Wilcoxon tests satisfy $p < 0.001$.}
\label{tab:significance}
\setlength{\tabcolsep}{6pt}
\renewcommand{\arraystretch}{1.13}
\begin{tabular*}{\textwidth}{@{\extracolsep{\fill}}lcccc}
\toprule
Comparator & Mean $\Delta\text{WAPE}$ & Bootstrap 95\% CI & Store Win Rate & Paired Wilcoxon $p$ \\
\midrule
Seasonal Naive (DOW) & -0.0868 & [-0.0905, -0.0830] & 95.9\% & $<0.001$ \\
TFT~\citep{lim2021temporal} & -0.0259 & [-0.0275, -0.0243] & 91.7\% & $<0.001$ \\
DeepAR~\citep{salinas2020deepar} & -0.0229 & [-0.0244, -0.0214] & 92.0\% & $<0.001$ \\
N-BEATSx~\citep{olivares2023neural} & -0.0240 & [-0.0257, -0.0221] & 92.8\% & $<0.001$ \\
TiDE~\citep{das2023long} & -0.0247 & [-0.0263, -0.0230] & 94.6\% & $<0.001$ \\
TimeXer~\citep{wang2024timexer} & -0.0176 & [-0.0191, -0.0158] & 82.8\% & $<0.001$ \\
LightGBM + Priors (M5 Champ.) & -0.0150 & [-0.0166, -0.0133] & 82.4\% & $<0.001$ \\
TFT + ConcatPrior & -0.0026 & [-0.0033, -0.0019] & 67.0\% & $<0.001$ \\
THEM (w/o Cross-Attn) & -0.0027 & [-0.0033, -0.0021] & 66.9\% & $<0.001$ \\
THEM (w/o Phase Conv) & -0.0033 & [-0.0042, -0.0025] & 63.7\% & $<0.001$ \\
\bottomrule
\end{tabular*}
\end{table}

Figure~\ref{fig:sig}a summarizes the store-level rank ordering via the Nemenyi MCB test \citep{koning2005m3}, backed by a highly significant omnibus Friedman test ($\chi^2(10) = 9{,}780.4$, $p < 0.001$).\footnote{The Friedman statistic $\chi^2(10) = 9{,}780.4$ is computed from the unrounded store-level mean ranks; recomputing directly from the two-decimal ranks displayed in Table~\ref{tab:main} yields approximately $9{,}784$ due to rounding.} THEM achieves a mean store rank of $\mathbf{2.70}$, outperforming the second-best model (\texttt{THEM (w/o Phase Conv)}, labeled \texttt{THEM-NoCv} in Figure~\ref{fig:sig}a, rank $3.37$) by $0.67$ rank units ($1.9\times\,\text{CD}_{95}$) and \texttt{TFT + ConcatPrior} (rank $3.48$) by $0.78$ rank units ($2.2\times\,\text{CD}_{95}$); both margins exceed the 95\% critical distance ($\text{CD}_{95} = 0.359$), and the margin over \texttt{TFT + ConcatPrior} is more than double $\text{CD}_{95}$. Every pairwise test in the top row of Figure~\ref{fig:sig}b confirms a statistically significant advantage for THEM over all ten comparators ($p < 0.001$).

\begin{figure}[!htbp]
    \centering
    \includegraphics[width=0.95\textwidth]{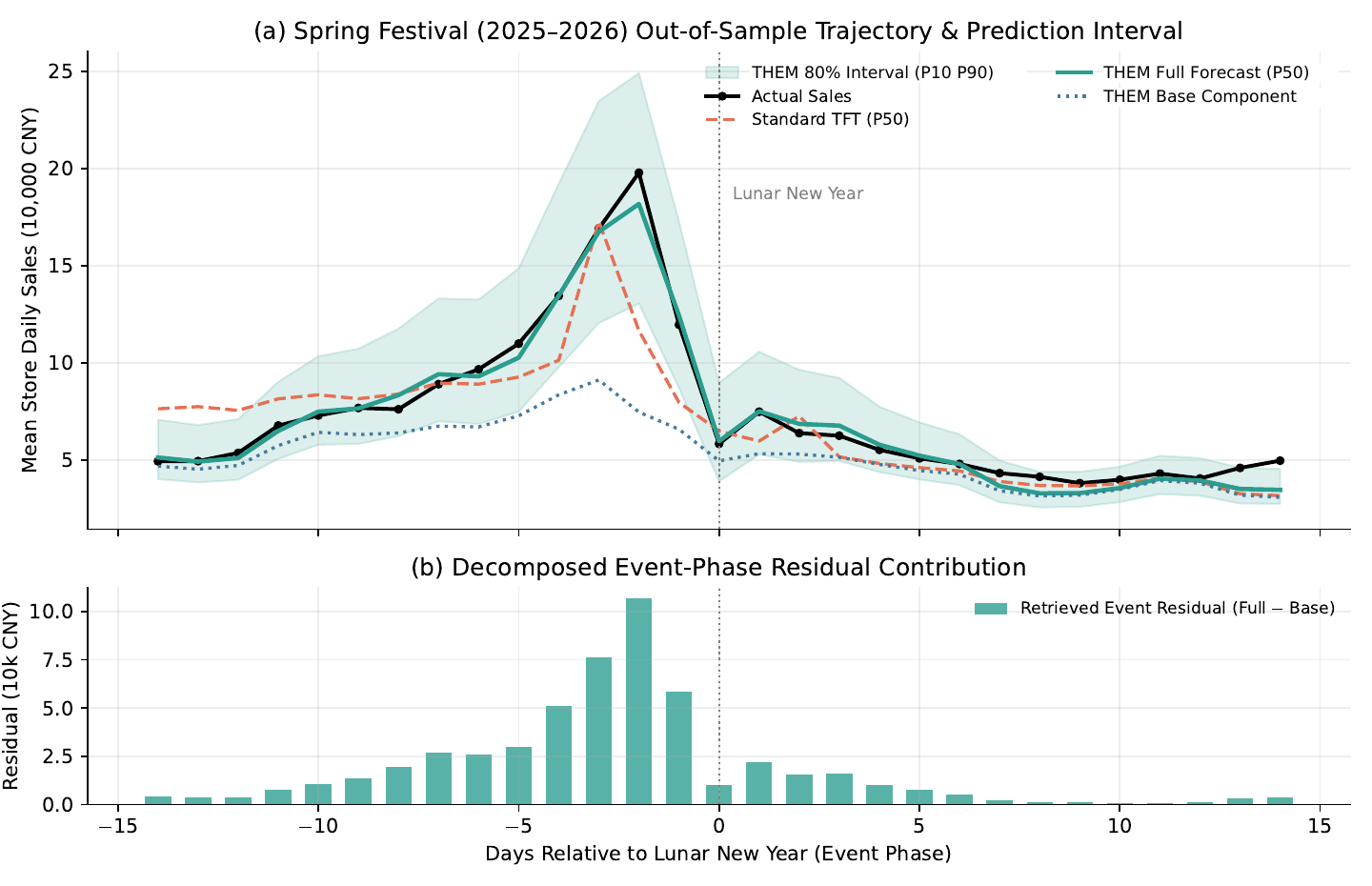}
    \caption{Out-of-sample Spring Festival (2025--2026) forecast trajectory and additive signal decomposition across active test stores: (a) actual mean daily store revenue compared against standard TFT and THEM (smooth base component, full P50 forecast, and P10--P90 interval); (b) decomposed event-phase residual contribution (Full $-$ Base).}
    \label{fig:decomp}
\end{figure}

Figure~\ref{fig:decomp} illustrates THEM's decomposed forecasts across the 29-day window ($\phi \in [-14, +14]$) around the 2025 and 2026 Spring Festivals. Standard TFT severely under-predicts the pre-festival peak on $\phi = -2$ (actual $19.8 \times 10^4$ CNY vs.\ TFT $11.7 \times 10^4$ CNY) and responds slowly to the abrupt Lunar New Year Day drop ($\phi = 0$). THEM separates the prediction into a smooth baseline ($3.1$--$9.1 \times 10^4$ CNY) plus an event-phase residual peaking at $+10.7 \times 10^4$ CNY on $\phi = -2$ and falling to $+1.0 \times 10^4$ CNY on $\phi = 0$, while widening the P10--P90 interval in step with pre-festival demand volatility.

\begin{table}[!htbp]
\centering\footnotesize
\caption{Cross-sectional out-of-sample forecasting accuracy (WAPE, 3-seed mean) stratified by urban/county location, store floor-area quartiles, and macro-economic regions across $N = 1,769$ active test stores ($1,752$ stores across the three displayed multi-enterprise regions; see note). Numbers in parentheses denote active store counts. Best in \textbf{bold}; second best \underline{underlined}.}
\label{tab:subgroups}
\setlength{\tabcolsep}{4.5pt}
\renewcommand{\arraystretch}{1.13}
\begin{tabular*}{\textwidth}{@{\extracolsep{\fill}}llcccccc}
\toprule
Dimension & Subgroup ($N$) & TFT & DeepAR & TimeXer & LightGBM & TFT+ConcatPrior & THEM \\
\midrule
Store Location & Urban Stores (936) & 0.2049 & 0.1995 & 0.1909 & 0.1888 & \underline{0.1738} & \textbf{0.1703} \\
Store Location & County Stores (833) & 0.2197 & 0.2144 & 0.2085 & 0.2022 & \underline{0.1821} & \textbf{0.1800} \\
Store Area & Q1 (Smallest) (443) & 0.2094 & 0.2059 & 0.2005 & 0.2029 & \underline{0.1915} & \textbf{0.1901} \\
Store Area & Q2 (442) & 0.2035 & 0.1982 & 0.1960 & 0.1930 & \underline{0.1798} & \textbf{0.1769} \\
Store Area & Q3 (442) & 0.1856 & 0.1813 & 0.1776 & 0.1765 & \underline{0.1627} & \textbf{0.1592} \\
Store Area & Q4 (Largest) (442) & 0.2198 & 0.2140 & 0.2053 & 0.1997 & \underline{0.1803} & \textbf{0.1776} \\
Macro Region & Eastern China (672) & 0.2043 & 0.1990 & 0.1948 & 0.1936 & \underline{0.1761} & \textbf{0.1745} \\
Macro Region & Central China (740) & 0.2156 & 0.2106 & 0.2036 & 0.1962 & \underline{0.1757} & \textbf{0.1728} \\
Macro Region & Western China (340) & 0.2215 & 0.2157 & 0.2035 & 0.1998 & \underline{0.1863} & \textbf{0.1821} \\
\bottomrule
\end{tabular*}
\begin{tablenotes}
\textit{Note.} The remaining 17 active test stores in Northeastern China belong to a single retail enterprise and are omitted from the regional breakdown due to limited cross-enterprise representativeness, while remaining included in the overall, location, and floor-area results ($N = 1,769$).
\end{tablenotes}
\end{table}

Two additional diagnostics round out these findings across all 104,638 test windows. First, among the linear holiday-regression baselines in Table~\ref{tab:main}, \texttt{RegAR-Calendar} records $0.2496$ WAPE ($0.4165$ Spring Festival) and adding the four-source priors (\texttt{RegAR-Calendar + Priors}) lowers WAPE to $0.2337$ ($0.3642$ Spring Festival, $-12.6\%$), confirming that causal event priors help linear models too while nonlinear attention-based fusion is required to reach $0.1751$ WAPE. Second, as detailed in Appendix~\ref{app:compute} (Table~\ref{tab:sensitivity_stat}), expanding THEM's active event-window radius $W_{\text{ev}} \in \{0, \pm 7, \pm 14, \pm 21\}$ days lowers overall WAPE monotonically with diminishing marginal returns---from $0.2122$ ($W_{\text{ev}}=0$) to $0.1875$ ($\pm 7$), $0.1791$ ($\pm 14$), and $0.1751$ ($\pm 21$)---showing that capturing both the two-week pre-festival buildup and post-holiday normalization tail drives accuracy and saturates smoothly by $\pm 21$ days.

\subsection{Cross-Sectional Stratification Across Store Locations, Sizes, and Regions}
To verify that aggregate gains hold across diverse retail segments rather than concentrating in a single store type, Table~\ref{tab:subgroups} stratifies 3-seed out-of-sample WAPE by urban versus county location, store floor-area quartiles (Q1 smallest to Q4 largest), and China's three multi-enterprise macro-economic regions.

THEM records the lowest WAPE in every reported stratum (covering all $N = 1,769$ active test stores in the location and floor-area breakdowns, and the $1,752$ stores across Eastern, Central, and Western China; the remaining 17 active stores in Northeastern China belong to a single enterprise and are excluded from the regional rows while retained in all other metrics). Two operational patterns emerge. First, county-level stores experience sharper holiday demand swings due to pre-Spring Festival return migration; on these 833 county stores, standard TFT records $0.2197$ WAPE and LightGBM $0.2022$, whereas THEM reaches $0.1800$ ($-18.1\%$ vs.\ TFT and $-11.0\%$ vs.\ LightGBM), while also leading on the 936 urban stores ($0.1703$). Second, THEM leads across every floor-area quartile---from small community stores (Q1: $0.1901$ vs.\ LightGBM $0.2029$) to large-format supermarkets (Q4: $0.1776$ vs.\ LightGBM $0.1997$ and TFT $0.2198$, a $-19.2\%$ error reduction)---as well as across Eastern ($0.1745$), Central ($0.1728$), and Western China ($0.1821$).

\subsection{Computational Complexity and Practical Scalability}
For enterprise deployment, forecasting improvements must remain practical to train and serve at scale \citep{xu2025multiscale,zanotti2025retraining}. As reported in Appendix~\ref{app:compute} (Table~\ref{tab:compute_quantiles}), THEM uses $193.5\text{K}$ trainable parameters---fewer than DeepAR ($242.4\text{K}$), TimeXer ($228.8\text{K}$), N-BEATSx ($293.9\text{K}$), and TiDE ($298.3\text{K}$), adding $11.1\text{K}$ parameters ($+6.1\%$) over standard TFT ($182.4\text{K}$). On a single NVIDIA Tesla V100-32GB GPU, 10-epoch training over 157,990 windows finishes in $179.5\text{s}$ ($2.1\times$ faster than training three quantile LightGBM ensembles on multi-core CPUs at $370.6\text{s}$). Although the recurrent-attention backbone has higher batch inference latency ($18.4\text{ms}$ per 1,024 store-windows) than purely feedforward architectures such as TiDE ($2.5\text{ms}$) and N-BEATSx ($2.9\text{ms}$), generating daily 28-day probabilistic forecasts for all 3,971 stores takes under $0.08$ seconds.

%% ============================================================
\clearpage
\section{Conclusions}
\label{sec:conc}

Moving lunar holidays, statutory adjusted workdays, and store-level amplitude heterogeneity remain major failure modes for multi-horizon retail demand forecasting. We introduced the Transformer With Hierarchical Event Memory (THEM), an end-to-end probabilistic forecasting framework that embeds a causal four-level event-phase memory into temporal self-attention. Using multi-scale depthwise convolutions ($k \in \{1,3,5\}$) to absorb calendar-shift jitter, coverage-masked cross-attention to weight hierarchical store and peer trajectories, uncompressed decoder fusion, and residual non-crossing quantile calibration, THEM brings cross-year holiday history into 28-day forecasts without lengthening the lookback encoder.

Evaluated under a strict 28-day chronological embargo across 3,971 Chinese retail stores (104,638 out-of-sample windows and 2.93 million store-days), THEM outperforms ten competing benchmarks and ablations---including LightGBM + Priors, DeepAR, N-BEATSx, TiDE, TimeXer, and standard TFT---on point, probabilistic, and inventory-aligned criteria. It lowers overall WAPE by $10.4\%$--$17.5\%$, cuts Spring Festival WAPE by $24.0\%$--$36.1\%$ relative to LightGBM and TFT while maintaining parity on normal days, reduces high-service-level event Newsvendor mismatch cost by $23.8\%$, and attains the top Nemenyi MCB store rank ($2.70$) with only $193.5\text{K}$ parameters. Paired Wilcoxon tests favor THEM in all ten comparisons ($p < 0.001$ for each).

Three directions merit future investigation. First, our evaluation uses daily store-level revenue from a single national market; testing event-phase retrieval on intermittent SKU-by-store count series and other moving-calendar regimes (such as Ramadan, Diwali, or Easter) will establish cross-market generality. Second, replacing fixed enterprise and provincial peer rules and the uniform $\pm 21$-day event window with learned store-similarity graphs or adaptive event boundaries could further improve cross-series pooling. Third, extending the calibration head to full predictive densities or integrating post-hoc hierarchical forecast reconciliation across store, regional, and chain totals offers a natural path toward unified retail inventory planning.

\subsection*{Data Availability and Reproducibility}
The transaction-level store sales panel used in this study is proprietary commercial retail data governed by a non-disclosure agreement with the data provider and cannot be publicly redistributed. Complete source code for the THEM architecture, causal window construction, evaluation metrics, and synthetic-panel reproduction scripts will be released in a public repository upon publication.

\subsection*{Conflicts of Interest}
The authors declare that they have no known competing financial interests or personal relationships that could have appeared to influence the work reported in this paper.

\FloatBarrier
\bibliographystyle{unsrtnat}
\bibliography{references}

\clearpage
\makeatletter
\setlength{\@fptop}{0pt}
\makeatother
\appendix
\setlength{\intextsep}{10pt plus 1pt minus 1pt}
\setlength{\textfloatsep}{10pt plus 1pt minus 1pt}
\renewcommand{\thetable}{\Alph{section}.\arabic{table}}
\renewcommand{\thefigure}{\Alph{section}.\arabic{figure}}
\setcounter{table}{0}
\setcounter{figure}{0}
% Keep appendix hyperlinks distinct from the main-text figures and tables.
\renewcommand*{\theHfigure}{appendix.\Alph{section}.\arabic{figure}}
\renewcommand*{\theHtable}{appendix.\Alph{section}.\arabic{table}}

\section{Validation Convergence and Computational Complexity}
\label{app:compute}

\subsection{Validation Convergence Trajectories}
\begin{figure}[!htbp]
    \centering
    \includegraphics[width=0.98\textwidth]{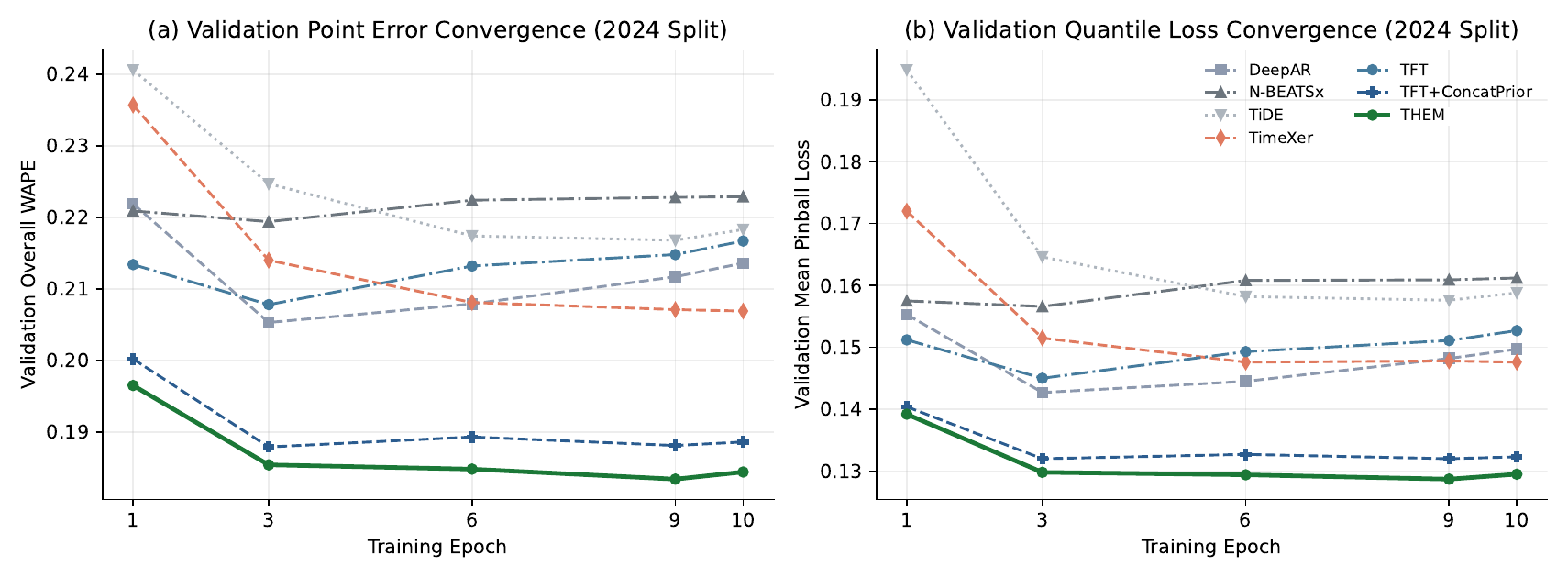}
    \caption{Validation-set convergence trajectories across epochs on the 2024 split (102,251 windows): (a) validation overall WAPE; (b) validation Mean Pinball Loss across $q \in \{0.1, 0.5, 0.9\}$.}
    \label{fig:convergence}
\end{figure}

Figure~\ref{fig:convergence} reports the validation-split (2024, 102,251 windows) convergence trajectories of overall WAPE and Mean Pinball Loss across training epochs for the seven distinct neural architectures under the shared cosine annealing schedule. Whereas recurrent and standard transformer baselines without event-phase retrieval plateau above $0.206$ WAPE (or exhibit mild late-epoch overfitting once local encoder patterns are memorized), \texttt{TFT + ConcatPrior} and \texttt{THEM} converge rapidly within three epochs and continue refining multi-horizon representations smoothly through epoch 9--10, with \texttt{THEM} maintaining the lowest validation error on both point and quantile criteria throughout training.

\clearpage
\subsection{Parameter Footprint, GPU Runtime, and Per-Quantile Pinball Breakdown}
Table~\ref{tab:compute_quantiles} presents the trainable parameter counts, single-seed 10-epoch training times, and batch inference latencies measured on an NVIDIA Tesla V100-32GB GPU, alongside the disaggregated out-of-sample Pinball Losses at the lower ($q=0.1$), median ($q=0.5$), and upper ($q=0.9$) quantiles. THEM achieves the lowest Pinball Loss simultaneously at all three quantile levels ($0.0649$, $0.1751$, and $0.1295$), confirming symmetric improvements across both left-tail markdown risk and right-tail safety-stock protection with minimal computational overhead over standard TFT.

\begin{table}[!htbp]
\centering\footnotesize
\caption{Computational complexity on a single NVIDIA Tesla V100-32GB GPU (parameter count, 10-epoch training time per seed, and inference latency per 1,024 windows) alongside per-quantile Pinball Loss ($q \in \{0.1, 0.5, 0.9\}$). Best in \textbf{bold}; second best \underline{underlined}.}
\label{tab:compute_quantiles}
\setlength{\tabcolsep}{3.3pt}
\renewcommand{\arraystretch}{1.13}
\begin{tabular*}{\textwidth}{@{\extracolsep{\fill}}lcccccc}
\toprule
Model & Params & Train Time (s) & Infer (ms / 1k) & Pinball ($q=0.1$) & Pinball ($q=0.5$) & Pinball ($q=0.9$) \\
\midrule
TFT~\citep{lim2021temporal} & 182.4K & 156.8 & 16.9 & 0.0835 & 0.2122 & 0.1575 \\
DeepAR~\citep{salinas2020deepar} & 242.4K & 99.0 & 3.2 & 0.0808 & 0.2068 & 0.1508 \\
N-BEATSx~\citep{olivares2023neural} & 293.9K & 104.3 & 2.9 & 0.0746 & 0.2051 & 0.1543 \\
TiDE~\citep{das2023long} & 298.3K & 104.0 & 2.5 & 0.0835 & 0.2045 & 0.1610 \\
TimeXer~\citep{wang2024timexer} & 228.8K & 121.0 & 3.6 & 0.0694 & 0.1996 & 0.1543 \\
LightGBM + Priors (M5 Champ.) & -- & 370.6 & -- & 0.0703 & 0.1954 & 0.1566 \\
TFT + ConcatPrior & 184.3K & 161.9 & 17.2 & 0.0672 & 0.1779 & \underline{0.1313} \\
THEM (w/o Cross-Attn) & 193.5K & 173.8 & 18.1 & \underline{0.0662} & \underline{0.1773} & 0.1318 \\
THEM (w/o Phase Conv) & 193.5K & 175.4 & 18.3 & 0.0667 & 0.1779 & 0.1316 \\
THEM (Proposed) & 193.5K & 179.5 & 18.4 & \textbf{0.0649} & \textbf{0.1751} & \textbf{0.1295} \\
\bottomrule
\end{tabular*}
\begin{tablenotes}
\textit{Note.} Ablation variants bypass the corresponding operation during the forward pass while retaining the full module definition, leaving the nominal parameter count unchanged.
\end{tablenotes}
\end{table}

\subsection{Event-Window Radius Sensitivity Analysis}
Table~\ref{tab:sensitivity_stat} evaluates the sensitivity of THEM to the active retrieval window radius $W_{\text{ev}} \in \{0, \pm 7, \pm 14, \pm 21\}$ days on the identical 104,638-window test split. At $W_{\text{ev}} = 0$, event retrieval is inactive and THEM reduces structurally to standard TFT ($0.2122$ WAPE). Expanding the active window from $0$ to $\pm 7$ days captures the immediate holiday peak and drop ($-0.0247$ WAPE), expanding to $\pm 14$ days captures the two-week pre-festival stockpiling buildup ($-0.0084$ WAPE), and expanding to $\pm 21$ days captures outer post-holiday normalization ($-0.0040$ WAPE) with clear diminishing marginal gains.

\begin{table}[!htbp]
\centering\footnotesize
\caption{Sensitivity of THEM out-of-sample accuracy across 104,638 test windows (2.93M store-days) to the active event-window radius $W_{\text{ev}} \in \{0, \pm 7, \pm 14, \pm 21\}$ days ($W_{\text{ev}}=0$ corresponds to standard TFT without event retrieval). Best in \textbf{bold}.}
\label{tab:sensitivity_stat}
\footnotesize
\setlength{\tabcolsep}{3.2pt}
\resizebox{\textwidth}{!}{%
\begin{tabular}{lccccccc}
\toprule
Active Event-Window Configuration & \shortstack{Overall\\WAPE} & \shortstack{Event\\WAPE} & Spring Fest. & WRMSSE & MASE & \shortstack{Mean\\Pinball} & \shortstack{NV-Cost\\(CR=0.9)} \\
\midrule
THEM ($W_{\text{ev}} = 0$, Standard TFT) & 0.2122 & 0.2376 & 0.3270 & 1.2329 & 0.7510 & 0.1511 & 0.8532 \\
THEM ($W_{\text{ev}} = \pm 7$ days) & 0.1875 & 0.2008 & 0.2488 & 1.0483 & 0.7360 & 0.1321 & 0.7121 \\
THEM ($W_{\text{ev}} = \pm 14$ days) & 0.1791 & 0.1883 & 0.2162 & 1.0169 & 0.7314 & 0.1261 & 0.6689 \\
\textbf{THEM ($W_{\text{ev}} = \pm 21$ days, Default)} & \textbf{0.1751} & \textbf{0.1833} & \textbf{0.2091} & \textbf{0.9885} & \textbf{0.7182} & \textbf{0.1231} & \textbf{0.6503} \\
\bottomrule
\end{tabular}}
\end{table}

\clearpage
\section{Incremental Information of the 24 Chinese Solar Terms}
\label{app:solar}
\setcounter{table}{0}

The 24 Chinese solar terms (\emph{jieqi}) mark fixed solar longitudes and fall on Gregorian dates that move by at most one day between years. A model with day-of-year harmonics and weekday and holiday indicators can therefore locate them without extra covariates. We test whether solar-term dates add predictive information about daily store sales beyond that calendar block, using both national daily store sales totals and a 161-store subsample (every 20th store, 173,848 store-days).

The baseline model (M0) combines the calendar covariates (weekday, ten day-of-year Fourier harmonics, calendar type, month boundaries, consecutive rest/work runs, and 13 consumer-event dates), event-phase windows for Spring Festival, Labor Day, and National Day, and meteorological controls used solely for this diagnostic test (mean temperature and its square, precipitation, a rain-day indicator, and high- and low-temperature indicators). M1 adds 24 dummies marking each solar term's day; M2 adds 24 dummies marking the solar term's day and the two adjacent days. Models are estimated by OLS with an expanding window: for each test year 2024 and 2025, coefficients are fitted on all earlier years and evaluated by out-of-sample log MAE, $|\log y - \log \hat{y}|$. As a nonlinear check, the comparison is repeated with gradient-boosted trees (\texttt{HistGradientBoostingRegressor}) under strong and weak regularization. For a placebo check, 200 sets of 24 recurring day-of-year dates are drawn at random and M1 and M2 are refitted with each set.

Table~\ref{tab:solar} reports the results. Solar-term dummies leave out-of-sample error essentially unchanged. On the national daily total, M1 changes log MAE by $+0.07\%$ in 2024 and $-0.22\%$ in 2025 ($-0.07\%$ pooled), and M2 by $+0.14\%$ and $-0.21\%$ ($-0.03\%$ pooled). The 161-store panel gives $+0.08\%$ and $-0.00\%$. The tree models split on none of the 24 columns, leaving predictions identical; regressing the training residuals on the 24 dummies gives $F = 0.366$ ($p = 0.998$, $R^2 = 0.006$). In the placebo runs, the mean change from 24 random dates is $-0.229\%$ for M1 (5th--95th percentile $[-0.637\%, +0.120\%]$). The actual solar-term change of $-0.219\%$ lies at the 48th percentile ($p = 0.48$), and M2's $-0.209\%$ lies at the 93rd percentile ($p = 0.93$). Among the 24 individual residual $t$-tests, only one exceeds $|t| = 2$ (Qingming, $-18.3\%$, $t = -2.46$), consistent with chance under 24 tests and confounded by Qingming being a statutory holiday.

These diagnostics show no detectable solar-term signal at the level of daily store revenue totals, so solar terms are omitted from our main covariates. Category-level seasonal responses tied to specific solar terms are averaged out at the store-total level and remain outside this test.

\begin{table}[!htbp]
\centering\footnotesize
\caption{Incremental-information test for the 24 Chinese solar terms on daily store sales. M0: calendar covariates, event-phase windows, and meteorological controls; M1 adds 24 solar-term day dummies; M2 adds 24 dummies for the solar-term day and its two adjacent days. Entries are out-of-sample log MAE under expanding-window estimation; $\Delta$ is the percentage change from M0. Dashes mark settings not estimated.}
\label{tab:solar}
\footnotesize
\setlength{\tabcolsep}{4.5pt}
\renewcommand{\arraystretch}{1.02}
\begin{tabular*}{\textwidth}{@{\extracolsep{\fill}}llcccccc}
\toprule
Sample & Estimator & Year & M0 & M1 & $\Delta$(M1) & M2 & $\Delta$(M2) \\
\midrule
\multicolumn{8}{l}{\textit{National daily sales total}} \\
 & OLS & 2024 & 0.28476 & 0.28495 & $+0.07\%$ & 0.28515 & $+0.14\%$ \\
 & OLS & 2025 & 0.27047 & 0.26988 & $-0.22\%$ & 0.26990 & $-0.21\%$ \\
 & OLS & 2024--2025 & 0.27762 & 0.27742 & $-0.07\%$ & 0.27754 & $-0.03\%$ \\
 & GBM (strong) & 2024 & 0.20431 & 0.20431 & $+0.00\%$ & -- & -- \\
 & GBM (strong) & 2025 & 0.12472 & 0.12472 & $+0.00\%$ & -- & -- \\
 & GBM (weak) & 2024 & 0.20851 & 0.20851 & $+0.00\%$ & -- & -- \\
 & GBM (weak) & 2025 & 0.12672 & 0.12672 & $+0.00\%$ & -- & -- \\
\midrule
\multicolumn{8}{l}{\textit{161-store panel (within-store demeaned)}} \\
 & OLS & 2024 & 0.36080 & 0.36109 & $+0.08\%$ & -- & -- \\
 & OLS & 2025 & 0.42653 & 0.42652 & $-0.00\%$ & -- & -- \\
 & GBM (strong) & 2025 & 0.41929 & 0.41954 & $+0.06\%$ & -- & -- \\
 & GBM (weak) & 2025 & 0.41768 & 0.41712 & $-0.13\%$ & -- & -- \\
\bottomrule
\end{tabular*}
\end{table}

\end{document}